\documentclass[10pt,twocolumn,letterpaper]{article}

\usepackage[pagenumbers]{cvpr} %

\usepackage{microtype}

\ifdefined\pdfsuppressptexinfo
\fi

\newcommand{\suppprefix}{Supp.~}
\AtEndPreamble{%
  \crefname{appendix}{\suppprefix Sec.}{\suppprefix Secs.}%
  \Crefname{appendix}{\suppprefix Sec.}{\suppprefix Secs.}%
  \crefname{suppfigure}{\suppprefix Fig.}{\suppprefix Figs.}%
  \Crefname{suppfigure}{\suppprefix Fig.}{\suppprefix Figs.}%
  \crefname{supptable}{\suppprefix Tab.}{\suppprefix Tabs.}%
  \Crefname{supptable}{\suppprefix Tab.}{\suppprefix Tabs.}%
  \crefname{suppequation}{\suppprefix Eq.}{\suppprefix Eqs.}%
  \Crefname{suppequation}{\suppprefix Eq.}{\suppprefix Eqs.}%
}

\definecolor{cvprblue}{rgb}{0.21,0.49,0.74}
\usepackage[pagebackref,breaklinks,colorlinks,allcolors=cvprblue]{hyperref}

\def\confName{CVPR}
\def\confYear{2027}

\title{Can Video Models Retake Dynamic Scenes from Extreme Viewpoints?}
\author{
Wei Cao$^{1}$ \quad Hao Zhang$^{1}$ \quad Jiapeng Tang$^{2}$ \quad Yuxuan Xue$^{3}$ \quad
Yulun Wu$^{1}$ \\ Yingying Li$^{1}$ \quad Ning Yu$^{4}$ \quad Yaoyao Liu$^{1}$ \\[0.4em]
{\normalsize $^{1}$University of Illinois Urbana-Champaign \quad $^{2}$Technical University of Munich} \\
{\normalsize $^{3}$University of T\"ubingen \quad $^{4}$Netflix} \\[0.4em]
{\normalsize \url{https://retakebench.cvmlgroup.web.illinois.edu/}}
}

\begin{document}
\addtocontents{toc}{\protect\setcounter{tocdepth}{-1}}

\twocolumn[{%
\renewcommand\twocolumn[1][]{#1}%
\maketitle
\vspace{-2.2em}
\begin{center}
  \captionsetup{type=figure}
  \includegraphics[width=\linewidth]{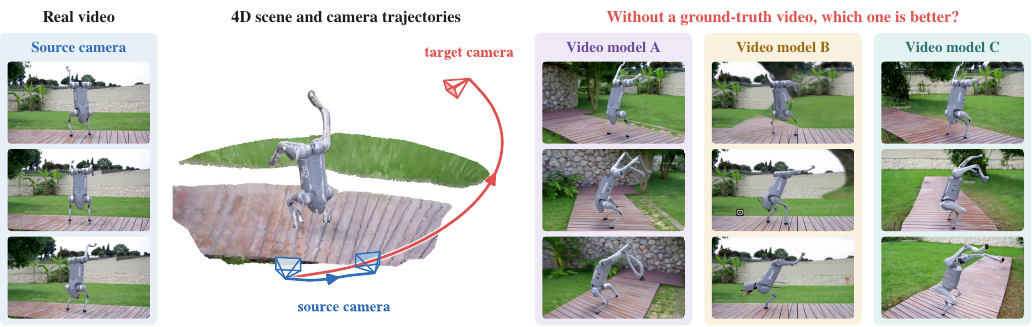}
  \captionof{figure}{\textbf{Can video models retake a dynamic scene from an extreme viewpoint?} A real video captures a dynamic scene with a single source camera (blue). We ask three video models to retake the same moment from a target camera (red) that orbits around the subject, drawn on the 4D scene of the moment (middle). Without a ground-truth video of the target view, which retake is better? We introduce RetakeBench, a benchmark that answers this question for real dynamic videos, even though their target views were never filmed.}
  \label{fig:teaser}
\end{center}
\vspace{1em}
}]

\begin{abstract}
Camera redirection aims to replay a monocular source video along a target trajectory.
Recent video models generate plausible redirected videos, but evaluations miss clear failures.
A generated video may ignore the trajectory, distort the moving subject, or misplace it in the target view.
Reliable evaluation needs references along the trajectory, yet existing sources are limited.
Synthetic data has a domain gap, multi-camera capture covers only recorded views, and most internet videos come from a single camera.
As a result, evaluations on real videos rely on realism or semantic metrics, which do not measure camera following or subject preservation.
To tackle this, we introduce \emph{RetakeBench}, an object-centric benchmark for evaluating camera redirection of real dynamic videos under extreme viewpoint changes.
Its training-free pipeline builds pseudo-4D ground truth by reconstructing each source video as a 4D scene and completing the moving subject, so the same dynamics can be retaken along multiple trajectories.
Based on this ground truth, we measure camera accuracy and propose object fidelity.
On 83 cases and seven models, CLIP, FID/FVD, and VBench often reward videos that miss the trajectory or break the subject, whereas our metrics agree with human judgment.
\end{abstract}

\section{Introduction}
\label{sec:intro}

\begin{figure*}[t]
  \centering
  \includegraphics[width=\linewidth]{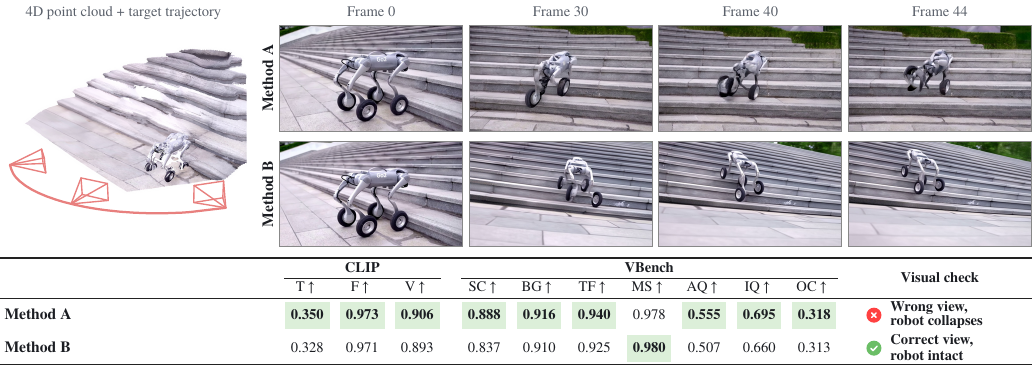}
  \caption{\textbf{High CLIP and VBench scores do not imply successful camera redirection.} A wheel-legged robot climbs stairs, and the target trajectory orbits $90^\circ$ around it. The left panel shows the 4D point cloud with the target trajectory, and each row shows one method along the trajectory, starting from the source view at frame 0. Below are their CLIP~\cite{radford2021learning} and VBench~\cite{huang2024vbench} scores (abbreviations in \cref{tab:benchmark_metrics}). In each column, the better of the two methods is shaded. Method A wins nine of the ten columns, yet its camera never reaches the target view and its robot collapses. Method B follows the trajectory and keeps the robot intact, as a visual check confirms.}
  \label{fig:metric_failure}
\end{figure*}

Camera redirection aims to replay a monocular source video along a target camera trajectory.
It enables post-capture viewpoint control over dynamic scenes~\cite{gao2021dynamic,van2024generative,wang2025bullettime}, with applications in free-viewpoint replay, augmented reality~\cite{azuma1997survey}, and world-model planning~\cite{lu2026self}.
Recent methods make this task increasingly plausible through camera-conditioned re-rendering~\cite{yan2025recammaster,park2025redirector} and 3D geometry guidance~\cite{yu2025trajectorycrafter,ren2025gen3c,song2026worldforge,mao2026manifold4d,yang2026neoverse,cao2026freeorbit4d}.
Beyond looking realistic, a generated video must follow the target trajectory and preserve the moving subject in the target view.
This is especially hard under extreme viewpoint changes, which reveal parts of the subject that the source camera never saw.

However, existing evaluations often rely on generic video quality or semantic similarity, which do not check whether the generated video follows the target trajectory or preserves the subject.
Consequently, a generated video can score well while ignoring the trajectory, distorting the subject, or misplacing it in the target view.
In \cref{fig:metric_failure}, CLIP and VBench prefer one method on nine of ten columns, although its camera never reaches the target view and its robot collapses.

\begin{figure*}[t]
    \centering
    \includegraphics[width=\linewidth]{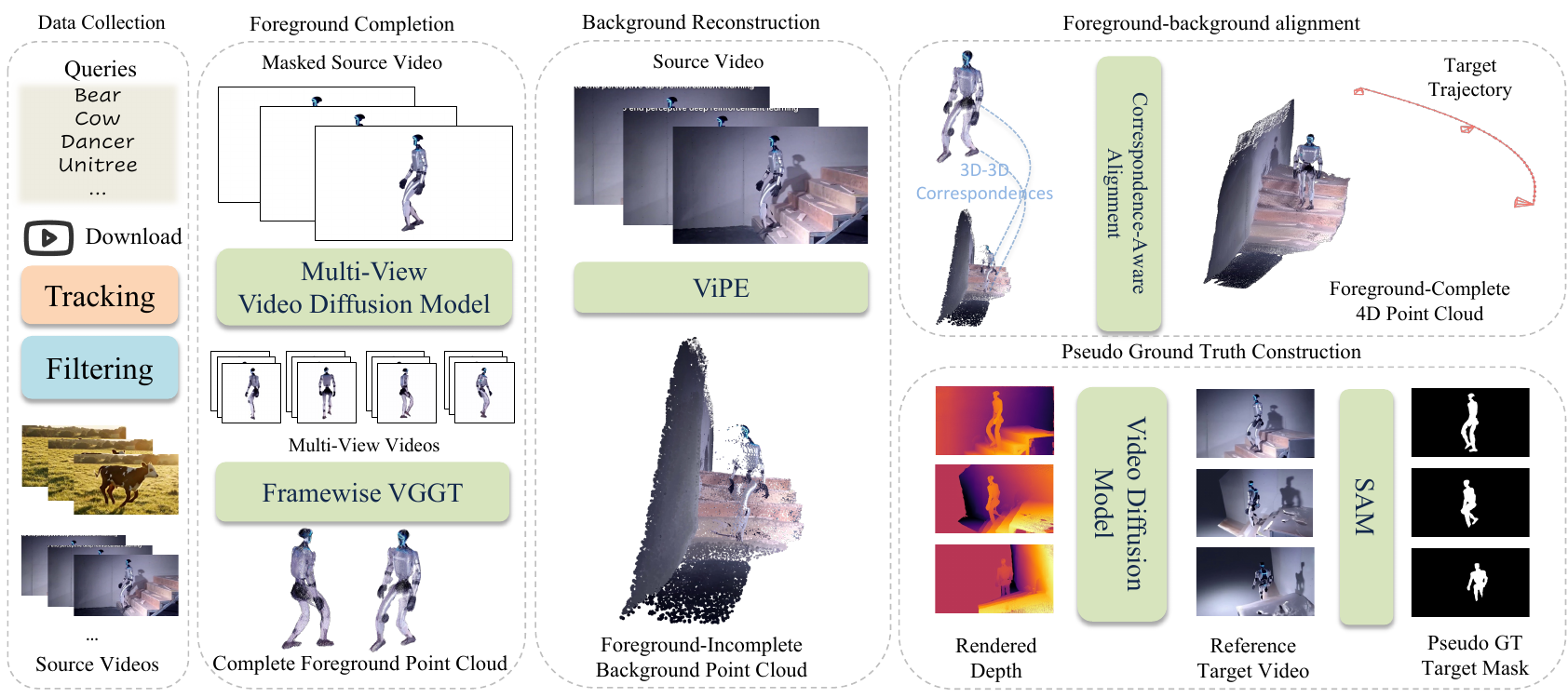}
    \caption{\textbf{RetakeBench construction pipeline.} Each source video and its subject masks feed two branches. One completes the subject from synthesized views, and the other reconstructs the background and the source cameras with ViPE~\cite{huang2025vipe}. 3D correspondences on the subject place the completed subject in the 4D scene. Rendering this scene along each target trajectory gives the target-view depth and a subject mask, which is refined into the pseudo ground-truth target mask.}
    \label{fig:pipeline}
\end{figure*}

Checking whether a generated video follows the target trajectory and preserves the subject requires references along that trajectory.
Such references require filming a moving subject from many viewpoints at once, including large-angle ones, and such real data are very limited.
Multi-view captures~\cite{li2022neural,iphone,vanhoorick2026anyview} cover only their fixed camera positions, synthetic and hybrid datasets~\cite{greff2022kubric,yan2025recammaster,yu2025trajectorycrafter,ren2025gen3c} differ from real footage, and most internet videos come from a single camera, so their target views were never filmed (\cref{fig:teaser}).
A benchmark must therefore construct references along large-angle trajectories for real dynamic videos, which also lets it check whether the subject's motion stays consistent across views.

To address this, we introduce \emph{RetakeBench}, an object-centric benchmark for evaluating camera redirection of real dynamic videos under extreme viewpoint changes.
Its training-free pipeline builds pseudo-4D ground truth by reconstructing each source video as a 4D scene and completing the moving subject where the source camera never saw it, so the same dynamics can be retaken along multiple target trajectories.
The 4D scene is reconstructed for every frame, so it records the subject's pose and position at each moment of the source video.
Rendering it along each target trajectory gives depth maps and subject masks that show where and in what pose the subject should appear at every moment of the target view.
With this ground truth, we check not only whether a generated video follows the target trajectory, but also whether the subject's motion in the target view stays consistent with the source video.
The benchmark contains $83$ cases from $62$ source videos of humans, robots, and animals, and most require extreme viewpoint changes.

We quantify camera following and subject consistency with two metrics.
For camera following, camera accuracy adapts camera-pose errors to measure whether the camera trajectory estimated from the generated video matches the target trajectory.
For subject consistency, we propose object fidelity, which checks in every frame whether the subject is detected, recognizable, and aligned with the pseudo ground-truth mask rendered for that moment.
Across seven recent camera redirection methods, CLIP, FID/FVD, and VBench often reward videos that miss the trajectory or break the subject, whereas our metrics agree with a blind user study.
These results also show that most current methods either do not reach the target view or distort the subject, leaving ample room for improvement.
Our contributions are:
\begin{itemize}
    \item We introduce RetakeBench, a scalable benchmark for camera redirection of real dynamic videos under extreme viewpoint changes. Its training-free pipeline builds pseudo-4D ground truth by reconstructing each source video as a 4D scene and completing the moving subject, so the same dynamics can be retaken along multiple target trajectories.
    \item We adapt camera-pose errors for camera accuracy and propose object-fidelity metrics, measuring whether a generated video follows the target trajectory and whether the subject remains recognizable and correctly localized.
    \item We benchmark seven recent camera redirection methods and show that common video metrics can miss visible task failures, while RetakeBench metrics expose errors in both camera following and subject preservation.
\end{itemize}

\section{Related Work}
\label{sec:related}

\paragraph{Camera redirection and camera-aware generation.}
Camera redirection aims to resynthesize a source video along a target camera trajectory~\cite{gao2021dynamic,yu2025trajectorycrafter,zhang2025recapture}.
Recent camera-aware generation methods use explicit camera conditioning and camera-control analysis~\cite{wang2024motionctrl,bahmani2024vd3d,bahmani2025ac3d}, ray, relative, or rotary camera encodings~\cite{he2024cameractrl,li2025cameras,park2025redirector}, metric-scale and reference-based camera control~\cite{li2025realcam,luo2025camclonemaster}, multi-video and time-camera control~\cite{kuang2024collaborative,wang2025bullettime}, and training-free guidance~\cite{hou2024training,song2026worldforge}.
They operate on images or videos through generative novel-view synthesis~\cite{van2024generative,yu2024viewcrafter,you2024nvs,vanhoorick2026anyview}, video re-rendering~\cite{yan2025recammaster,zhang2025recapture,huang2025spacetimepilot,paliwal2026reshoot}, spatiotemporal caches~\cite{ren2025gen3c}, geometry or 3D-tracking guidance~\cite{yu2025trajectorycrafter,hu2025ex,gu2025diffusion}, 4D geometric control~\cite{zheng2026versecrafter,cao20264director}, and 4D point-cloud or Gaussian proxies~\cite{lin2026vista4d,cao2026freeorbit4d,mao2026manifold4d,yang2026neoverse}.

\paragraph{Reference data and 4D reconstruction.}
Multi-view captures of dynamic scenes~\cite{iphone,li2022neural}, including the extreme-viewpoint AnyViewBench~\cite{vanhoorick2026anyview}, provide reference views only at their recorded cameras.
Camera-control models are trained on posed static scenes~\cite{zhou2018stereo,ling2024dl3dv}, driving data~\cite{sun2020scalability}, synthetic multi-view videos~\cite{greff2022kubric,van2024generative,yan2025recammaster}, or mixtures with web videos~\cite{yu2025trajectorycrafter,ren2025gen3c}, and pseudo-simulation~\cite{cao2025pseudo} renders reconstructed driving scenes from new viewpoints, where cameras rarely circle a moving subject.
Web-video datasets add labels, captions~\cite{activitynet,kay2017kinetics,abu2016youtube,hdvila100m,miech2019howto100m,webvid2m,chen2024panda,nan2024openvid,ju2025miradata} or source-camera poses, depth, and motion~\cite{rockwell2025dynamic,wang2025spatialvid}, and object-level 3D annotations and models~\cite{ma2023generating,ma2024imagenet3d,ji2026ac3s,fischer2024inemo} cover static objects in images.
Scene reconstruction methods~\cite{mildenhall2021nerf,tancik2023nerfstudio,kerbl20233d,charatan2024pixelsplat,chen2024mvsplat,jiang2025anysplat,gao2021dynamic,wang2025shape,lei2025mosca,zhang2024monst3r,teed2021droid,yang2024depth,li2025megasam,jiang2025geo4d,wu2026active} recover only what the source camera saw, whereas multi-view 4D generation~\cite{yao2025sv4d,zhang2025stable} and non-rigid shape reconstruction~\cite{cao2024motion2vecsets,tang2026motion2vecsets} can complete the unseen parts.
Following FreeOrbit4D~\cite{cao2026freeorbit4d}, RetakeBench reconstructs a 4D scene with a completed subject for each web video as pseudo-4D ground truth.

\begin{figure*}[t]
    \centering
    \includegraphics[width=\linewidth]{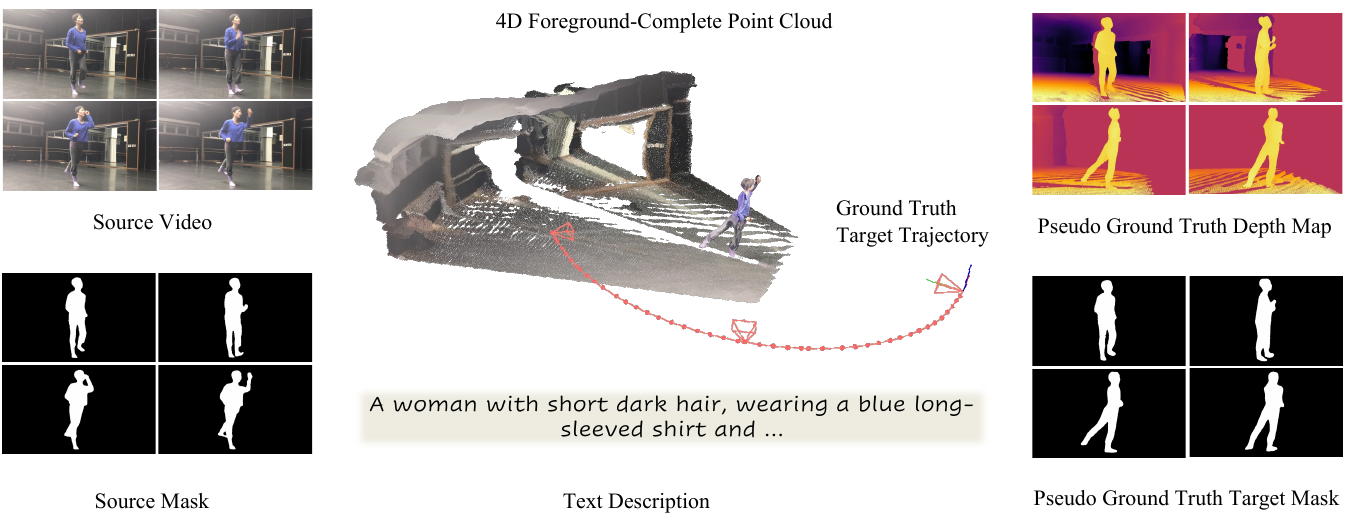}
    \caption{\textbf{Per-case data.} Each case contains a $45$-frame source video with subject masks, a completed 4D point cloud, a target trajectory, a text prompt, rendered target-view depth, and the pseudo ground-truth target mask used by object fidelity.}
    \label{fig:dataset_contents}
\end{figure*}

\paragraph{Evaluation of camera-controlled generation.}
Full-reference metrics such as PSNR~\cite{huynh2008scope}, SSIM~\cite{wang2004image}, and LPIPS~\cite{zhang2018unreasonable} need captured target views and penalize plausible content in regions that the source camera never saw.
FID~\cite{heusel2017gans}, FVD~\cite{unterthiner2019fvd}, CLIP~\cite{radford2021learning}, EvalCrafter~\cite{liu2024evalcrafter}, and VBench~\cite{huang2024vbench} score realism, semantics, and temporal quality but ignore the target trajectory.
WorldScore~\cite{duan2025worldscore} and 4DWorldBench~\cite{lu20254dworldbench} score camera control and video quality with networks and MLLM judges, Orbia~\cite{lu2026orbia} checks 3D consistency against RGB-D references, and CamWorldQA~\cite{li2026camworldqa} learns a no-reference score from human ratings, but none of them provides references for a moving subject along each target trajectory.
CameraBench~\cite{lin2025towards}, VMBench~\cite{ling2025vmbench}, and camera-pose errors~\cite{he2024cameractrl,yan2025recammaster,wang2025taming,vanhoorick2026anyview} measure camera or subject motion but do not jointly evaluate camera following, subject recognition, and target-view localization, which RetakeBench evaluates in every generated frame (\cref{sec:eval}).

\section{Benchmark Construction}
\label{sec:data}

To evaluate a generated video, we need to know where the target camera is at every moment and where and in what pose the moving subject should appear in its view.
A real video records only what the source camera saw, so such references do not exist for most target views.
We therefore construct \emph{pseudo-4D ground truth} for each source video.
We reconstruct the video as a per-frame 4D scene, complete the moving subject where the source camera never saw it, and define target trajectories in this scene, so all trajectories of a video share the same dynamics.
Rendering the scene along each trajectory gives the target-view depth and subject mask, and we refine the mask into the pseudo ground-truth target mask.
\Cref{fig:pipeline} summarizes the pipeline.
\Cref{sec:data:curation,sec:data:recon,sec:data:stats} describe source-video curation, reconstruction and rendering, and the resulting dataset.

\subsection{Source Videos}
\label{sec:data:curation}

We collect in-the-wild monocular videos of moving subjects that can be tracked and reconstructed reliably.
Following the web-video pipeline of Zhao~\etal~\cite{zhao2025web}, we search YouTube with category-level queries, split the downloaded videos into shots, and drop shots that are off-topic, contain a cut, or show little motion.
In each remaining shot, we track the subjects and obtain their foreground masks with Grounded-SAM~2~\cite{ren2024grounded}, which combines Grounding DINO~\cite{liu2023grounding} with SAM~2~\cite{ravi2024sam2}.
We discard tracks whose subject overlaps another object, is heavily occluded, touches the frame border, is too small, or cannot be cropped around it, tracks whose box jumps between frames, and tracks that fail a GPT-4o check on sampled frames.
Each remaining track is cropped with a fixed-size window that follows the subject and resized to $832\times480$, which gives an object-centric source video.
After a final manual review, these videos go to the 4D reconstruction stage (\cref{sec:data:recon}).

\subsection{Pseudo-4D Ground Truth}
\label{sec:data:recon}

Following FreeOrbit4D~\cite{cao2026freeorbit4d}, we reconstruct the moving subject and the static background separately, merge them into one 4D point cloud, and render it along each target trajectory to obtain the target-view references.
The supplement gives more details of each step.

\begin{figure*}[t]
    \centering
    \includegraphics[width=\linewidth]{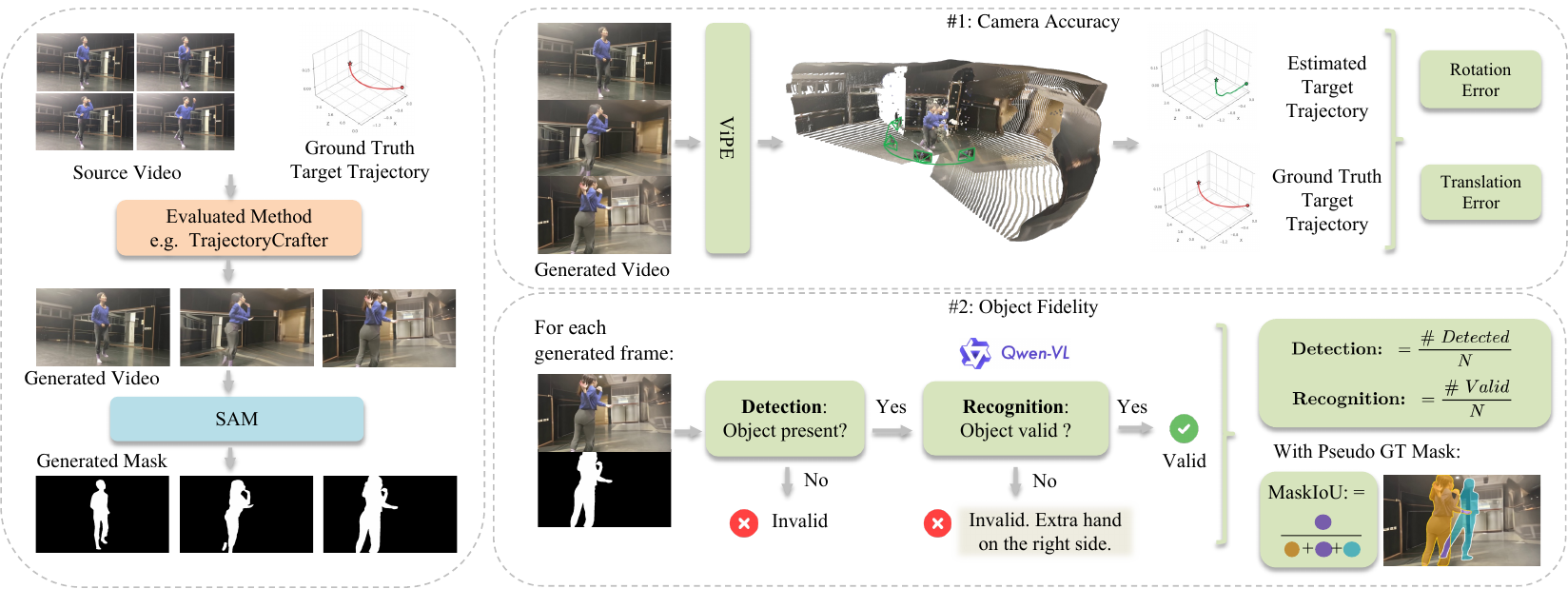}
    \caption{\textbf{RetakeBench metric protocol.} \textbf{Left.} The evaluated method generates a video from the source video and the target trajectory, and SAM~3~\cite{sam3} tracks the subject mask through it. \textbf{\#1 Camera accuracy.} ViPE~\cite{huang2025vipe} recovers the camera trajectory of the generated video, and rotation and translation errors compare it with the target trajectory. \textbf{\#2 Object fidelity.} In each generated frame, detection checks whether the subject is present, and Qwen3-VL~\cite{bai2025qwen3} rejects a badly broken subject, for example one with an extra limb. $D$ and $R$ are the fractions of detected and recognized frames, and MaskIoU compares the predicted and pseudo ground-truth target masks on recognized frames.}
    \label{fig:metrics}
\end{figure*}

\paragraph{Foreground completion.}
SV4D~2.0~\cite{yao2025sv4d} takes the masked subject (\cref{sec:data:curation}) and synthesizes views of it from four other viewpoints.
For every frame, VGGT-1B~\cite{wang2025vggt} predicts a 3D point for each pixel of the source view and the synthesized views.
We keep only the points that lie on the subject, which gives a complete point cloud of the subject in every frame.\looseness=-1

\paragraph{Background reconstruction.}
We reconstruct the background and the source cameras with ViPE~\cite{huang2025vipe}.
It gives the pose, intrinsics, and depth of every source frame, and unprojecting the background pixels of all frames gives a static point cloud, which forms the background of the 4D scene.
We define the target trajectories in the 4D scene and also evaluate the recovered camera motion in it (\cref{sec:eval}).

\paragraph{Foreground-background alignment.}
The completed subject comes from VGGT and the background from ViPE, so the two differ in scale and position.
ViPE also reconstructs the visible surface of the subject, and pixels inside the subject mask give 3D correspondences between this surface and the completed subject.
From these correspondences, we estimate a scale and a translation for every frame, smooth them over time, and apply them to the completed subject, which places it in the 4D scene.

\paragraph{Trajectories and rendering.}
Each target trajectory is a $45$-frame camera arc that starts at the first source camera and orbits the subject.
We target extreme viewpoint changes, so most arcs turn by $90^\circ$ to $120^\circ$ in yaw and end at sides of the subject that the source camera never saw.
Rasterizing the 4D point cloud along the arc gives a depth map and a subject mask for every target frame~\cite{cao2026freeorbit4d}.
The rendered mask is rough, so we refine it on a synthesized target-view video.
Wan2.2 VACE~\cite{wan22,jiang2025vace} synthesizes this video from the depth renders, the first source frame, and the text prompt.
We then prompt SAM~3~\cite{sam3} with the rendered mask of the first target frame and track the subject forward and backward through the video, which gives the pseudo ground-truth target mask.
The synthesized video only serves to refine the mask and is not used as ground truth (\cref{sec:data:stats}).

\subsection{Dataset Statistics}
\label{sec:data:stats}

\Cref{fig:dataset_contents} shows the data of one case.
RetakeBench contains $83$ cases from $62$ source videos, of which $24$ show robots, $23$ humans, $14$ animals, and one a mechanical gear.
Each case has $45$ frames at $832\times480$.
Most arcs ($78$ of $83$) turn by at least $90^\circ$, so the benchmark tests extreme viewpoint changes rather than small viewpoint shifts.
Besides turning around the subject, $41$ arcs also raise the camera to look down on it, and $30$ arcs move the camera closer to or farther from it, so the target views also vary in height and distance.
The construction pipeline is training-free, so new cases need no retraining and cost about $0.5$ A100-hours each ($\sim$40 A100-hours for all $83$ cases).
We do not use target-view RGB as ground truth, because the target views reveal regions that the source camera never saw, and these regions have many plausible appearances.
Camera accuracy is measured against the target trajectory, and object fidelity against the pseudo ground-truth target mask.
The supplement gives more statistics and the compute cost, and describes how we filter cases for safety and how we release the data.

\section{Benchmark Metrics}
\label{sec:eval}

A case consists of a source video $V=\{I_t\}_{t=1}^{T}$ and a target camera trajectory $\{\boldsymbol{\pi}_t\}_{t=1}^{T}$, and a method generates a video $\widehat{V}$ of length $T$.
Generic video metrics do not check whether $\widehat{V}$ follows the target trajectory, and camera-pose errors alone do not check the subject (\cref{sec:related}).
We therefore use two metrics (\cref{fig:metrics}).
\emph{Camera accuracy} (\cref{sec:eval:traj}) adapts camera-pose errors to check whether the camera trajectory recovered from $\widehat{V}$ follows the target trajectory.
We propose \emph{object fidelity} (\cref{sec:eval:subject}) to check in every frame whether the subject is recognizable and appears where the pseudo ground-truth target mask places it at that moment.

\subsection{Camera Accuracy}
\label{sec:eval:traj}

Camera accuracy measures whether the camera of $\widehat{V}$ moves along the target trajectory.
Every method receives the target trajectory, but its generated video may not follow it, and methods do not report the camera they actually render.
We therefore recover a camera trajectory $\{\widehat{\boldsymbol{\pi}}_t\}_{t=1}^{T}$ from each generated video in the same way for all methods and compare it with the target trajectory (\cref{fig:metrics}, \#1).

\paragraph{Pose recovery.}
We run ViPE~\cite{huang2025vipe} on each generated video with the same configuration as the source reconstruction.
This gives per-frame poses $\widehat{\boldsymbol{\pi}}_t=(\widehat{\mathbf{R}}_t,\widehat{\mathbf{c}}_t)$ with rotation $\widehat{\mathbf{R}}_t$ and camera position $\widehat{\mathbf{c}}_t$, and we express both trajectories relative to their first frame.
The recovered positions have their own per-video unit, so we convert them to the unit of the 4D scene with a scale $s$ estimated from the first-frame depths of the generated and source videos, which share the same first view (details in the supplement).

\paragraph{Rotation and translation error.}
Following camera-control works~\cite{he2024cameractrl,yan2025recammaster}, we compare each recovered pose with the target pose $\boldsymbol{\pi}_t=(\mathbf{R}_t,\mathbf{c}_t)$,
\begin{align}
    \mathrm{RotErr}_t &= \arccos\frac{\operatorname{tr}\bigl(\mathbf{R}_t\widehat{\mathbf{R}}_t^{\top}\bigr)-1}{2},
    \label{eq:roterr} \\
    \mathrm{TransErr}_t &= \bigl\lVert \mathbf{c}_t-\widehat{\mathbf{c}}_t/s\bigr\rVert_2,
    \label{eq:transerr}
\end{align}
where $\mathrm{RotErr}$ is in degrees and $\mathrm{TransErr}$ is in scene units.

\begin{figure*}[!t]
  \centering
  \includegraphics[width=\linewidth]{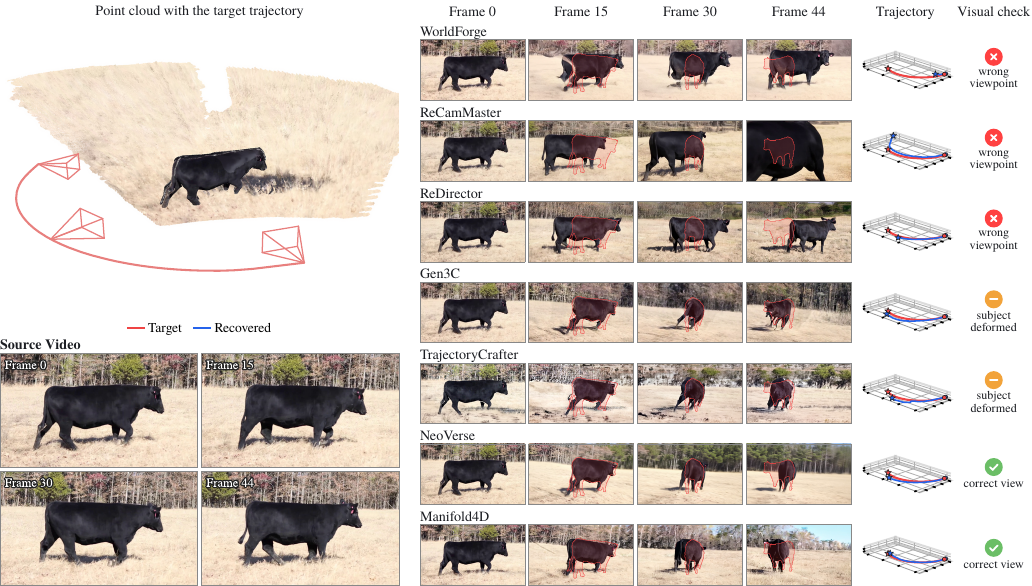}

  \vspace{4pt}

  \scriptsize
  \setlength{\tabcolsep}{2.2pt}
  \renewcommand{\arraystretch}{0.92}
  \resizebox{\linewidth}{!}{%
\begin{tabular}{l ccc ccccccc | cc cccc}
\toprule
 & \multicolumn{10}{c}{Traditional metrics} & \multicolumn{6}{c}{RetakeBench metrics} \\
\cmidrule(lr){2-11} \cmidrule(lr){12-17}
 & \multicolumn{3}{c}{CLIP $\uparrow$} & \multicolumn{7}{c}{VBench $\uparrow$} & \multicolumn{2}{c}{Camera acc. $\downarrow$} & \multicolumn{4}{c}{Object fidelity $\uparrow$} \\
\cmidrule(lr){2-4} \cmidrule(lr){5-11} \cmidrule(lr){12-13} \cmidrule(lr){14-17}
Method & T & F & V & SC & BG & TF & MS & AQ & IQ & OC & RotErr & TransErr & $D$ & $R$ & $\mathrm{cIoU}$ & $R{\cdot}\mathrm{cIoU}$ \\
\midrule
WorldForge & 0.292 & \underline{0.970} & 0.867 & 0.926 & \underline{0.930} & \textbf{0.955} & \textbf{0.981} & 0.436 & 0.699 & 0.289 & 54.79 & 0.618 & \textbf{1.000} & \textbf{1.000} & 0.458 & 0.458  \\
ReCamMaster & 0.297 & 0.953 & \underline{0.906} & \underline{0.930} & 0.918 & 0.931 & 0.961 & 0.425 & 0.708 & \underline{0.291} & 19.37 & 0.178 & \textbf{1.000} & \textbf{1.000} & 0.310 & 0.310  \\
ReDirector & \textbf{0.309} & \textbf{0.985} & \textbf{0.946} & \textbf{0.955} & \textbf{0.960} & \underline{0.939} & \underline{0.963} & \textbf{0.452} & \textbf{0.737} & \textbf{0.297} & 11.92 & 0.186 & \textbf{1.000} & \textbf{1.000} & 0.414 & 0.414  \\
Gen3C & 0.289 & 0.949 & 0.771 & 0.824 & 0.923 & 0.926 & 0.957 & 0.430 & 0.531 & 0.283 & 12.52 & 0.136 & \textbf{1.000} & 0.711 & \underline{0.674} & 0.479  \\
TrajectoryCrafter & 0.296 & 0.955 & 0.780 & 0.849 & 0.865 & 0.897 & 0.935 & 0.384 & 0.693 & 0.266 & 11.39 & 0.137 & \textbf{1.000} & 0.800 & 0.642 & 0.513  \\
NeoVerse & 0.294 & \underline{0.970} & 0.818 & 0.873 & 0.902 & 0.924 & 0.960 & \underline{0.437} & 0.666 & 0.275 & \underline{9.90} & \underline{0.112} & \textbf{1.000} & 0.956 & \textbf{0.697} & \textbf{0.666}  \\
Manifold4D & \underline{0.302} & 0.961 & 0.879 & 0.896 & 0.910 & 0.909 & 0.938 & 0.410 & \underline{0.733} & 0.287 & \textbf{3.67} & \textbf{0.054} & \textbf{1.000} & \textbf{1.000} & 0.564 & \underline{0.564}  \\
\bottomrule
\end{tabular}%
  }

  \caption{\textbf{Case-level comparison on a cow case} (yaw $-120^\circ$). \textbf{Left.} The completed 4D point cloud with the target trajectory, and the source video at frames 0, 15, 30, and 44. \textbf{Right.} The seven methods at the same frames, ordered from worst to best by their mean rank over $\mathrm{RotErr}$, $\mathrm{TransErr}$, and $R{\cdot}\mathrm{cIoU}$, with the pseudo ground-truth target mask in faint red from frame 15 on. Each row also shows the camera trajectory recovered by ViPE (blue) against the target (red) and the visual-check rating (\textcolor[HTML]{6BBE66}{$\checkmark$}~correct, \textcolor[HTML]{F2A33A}{$\ominus$}~partly correct, \textcolor[HTML]{FF4141}{$\times$}~wrong) with the main failure. \textbf{Table.} Per-case scores, without the distribution-level FID and FVD. $\mathrm{cIoU}$ abbreviates $\mathrm{cMaskIoU}$. \textbf{Bold} and \underline{underline} mark the best and second best in each column, with no second best when the best is tied.}
  \label{fig:case_main}
\end{figure*}

\subsection{Object Fidelity}
\label{sec:eval:subject}

A generated video can follow the target trajectory and still break or misplace the subject.
Object fidelity checks the subject in every generated frame with three tests in a row (\cref{fig:metrics}, \#2).
Detection checks whether the subject is still there, recognition checks whether it is recognizable, and MaskIoU checks whether it appears where the pseudo ground-truth target mask places it at that moment.

\paragraph{Predicted masks.}
Every target trajectory starts at the source camera, so the first generated frame should show the subject where the first source mask places it.
We therefore prompt SAM~3~\cite{sam3} with the centroid and bounding box of this mask and track the subject through the generated video, which gives a predicted mask in every frame.
The pseudo ground-truth target mask is never empty, so a frame where SAM loses the subject counts as undetected.

\paragraph{Detection and recognition.}
Detection checks whether SAM still finds the subject.
We set $\delta_t=1$ if the predicted mask at frame $t$ is not empty and $\delta_t=0$ otherwise.
Recognition then checks whether the detected subject is badly broken.
We crop the generated frame around the predicted mask and ask Qwen3-VL-32B~\cite{bai2025qwen3} whether the subject of the case's category is catastrophically broken (prompt in the supplement).
We ask only about severe breakage, because the target views reveal parts of the subject that the source camera never saw, and many appearances of these parts are plausible.
We set $\gamma_t=1$ if the frame is detected and passes this check, so $\gamma_t\le\delta_t$.
For instance, a human with an extra limb or a body melted into a blob fails recognition (\cref{fig:metrics}, \#2).
The detection and recognition rates are
\begin{equation}
    D = \frac{1}{T}\sum_{t=1}^{T}\delta_t,
    \qquad
    R = \frac{1}{T}\sum_{t=1}^{T}\gamma_t.
    \label{eq:detection_recognition}
\end{equation}

\paragraph{Object localization.}
Let $\mathrm{IoU}_t$ be the MaskIoU between the predicted mask and the pseudo ground-truth target mask at frame $t$.
$\mathrm{cMaskIoU}$ averages it over recognized frames, and $R{\cdot}\mathrm{cMaskIoU}$ averages it over all $T$ frames with non-recognized frames counted as zero,
\begin{align}
    \mathrm{cMaskIoU} &= \frac{\sum_{t}\gamma_t\,\mathrm{IoU}_t}{\sum_{t}\gamma_t},
    \label{eq:cmaskiou} \\
    R{\cdot}\mathrm{cMaskIoU} &= \frac{1}{T}\sum_{t=1}^{T}\gamma_t\,\mathrm{IoU}_t.
    \label{eq:rcmaskiou}
\end{align}
For each case, $R{\cdot}\mathrm{cMaskIoU}$ equals $R$ times $\mathrm{cMaskIoU}$.
It is our main object-fidelity score, since it is high only when the subject is both recognizable and in the right place.
We compute all four scores per case and then average them over the $83$ cases, so the average $R{\cdot}\mathrm{cMaskIoU}$ is not the product of the average $R$ and $\mathrm{cMaskIoU}$.

\section{Experiments}
\label{sec:exp}

We evaluate seven recent methods on RetakeBench.

\begin{table*}[!t]
\centering
\caption{\textbf{Benchmark-level comparison} on all $83$ cases, with traditional metrics on the left and RetakeBench metrics on the right. Rows are sorted by ascending $R{\cdot}\mathrm{cIoU}$. CLIP~\cite{radford2021learning}: text alignment (T), adjacent-frame consistency (F), and consistency with the source video (V). Dist.: FID~\cite{heusel2017gans} and FVD~\cite{unterthiner2019fvd} against the source videos. VBench~\cite{huang2024vbench}: subject consistency (SC), background consistency (BG), temporal flickering (TF), motion smoothness (MS), aesthetic quality (AQ), imaging quality (IQ), and overall consistency (OC). $\mathrm{cIoU}$ abbreviates $\mathrm{cMaskIoU}$. \textbf{Bold} and \underline{underline} mark the best and second best in each column, with no second best when the best is tied.}
\label{tab:benchmark_metrics}
\scriptsize
\setlength{\tabcolsep}{1.5pt}
\resizebox{\linewidth}{!}{%
\begin{tabular}{l ccc cc ccccccc | cc cccc}
\toprule
 & \multicolumn{12}{c}{Traditional metrics} & \multicolumn{6}{c}{RetakeBench metrics} \\
\cmidrule(lr){2-13}\cmidrule(lr){14-19}
 & \multicolumn{3}{c}{CLIP $\uparrow$} & \multicolumn{2}{c}{Dist. $\downarrow$} & \multicolumn{7}{c}{VBench $\uparrow$} & \multicolumn{2}{c}{Camera acc. $\downarrow$} & \multicolumn{4}{c}{Object fidelity $\uparrow$} \\
\cmidrule(lr){2-4}\cmidrule(lr){5-6}\cmidrule(lr){7-13}\cmidrule(lr){14-15}\cmidrule(lr){16-19}
Method & T & F & V & FID & FVD & SC & BG & TF & MS & AQ & IQ & OC & RotErr & TransErr & $D$ & $R$ & $\mathrm{cIoU}$ & $R{\cdot}\mathrm{cIoU}$ \\
\midrule
ReDirector~\cite{park2025redirector}               & 0.327 & 0.969 & 0.859 & 59.07 & 791.2 & 0.863 & 0.904 & 0.946 & 0.978 & 0.496 & 0.578 & \underline{0.277} & 11.74 & 0.532 & 0.943 & 0.892 & 0.227 & 0.213 \\
TrajectoryCrafter~\cite{yu2025trajectorycrafter}   & 0.324 & 0.958 & 0.827 & 84.00 & 1079.6 & 0.837 & 0.894 & 0.932 & 0.971 & 0.472 & \textbf{0.630} & 0.272 & 5.78 & 0.208 & \textbf{1.000} & 0.526 & \textbf{0.495} & 0.252 \\
ReCamMaster~\cite{yan2025recammaster}              & \underline{0.328} & 0.966 & \underline{0.883} & \textbf{50.54} & \underline{690.4} & \textbf{0.884} & 0.903 & \underline{0.953} & \underline{0.980} & \underline{0.513} & 0.608 & \underline{0.277} & 16.97 & 0.467 & 0.994 & 0.931 & 0.290 & 0.270 \\
Gen3C~\cite{ren2025gen3c}                          & 0.323 & 0.955 & 0.848 & 76.42 & 1018.1 & 0.839 & 0.901 & 0.942 & \underline{0.980} & 0.482 & 0.545 & 0.274 & 5.47 & 0.203 & \textbf{1.000} & 0.617 & \underline{0.485} & 0.297 \\
WorldForge~\cite{song2026worldforge}               & 0.325 & 0.964 & 0.878 & 53.41 & \textbf{610.7} & 0.878 & \underline{0.913} & \textbf{0.959} & \textbf{0.981} & 0.489 & 0.613 & \underline{0.277} & 30.16 & 0.716 & 0.998 & 0.886 & 0.421 & 0.373 \\
Manifold4D~\cite{mao2026manifold4d}                & \textbf{0.330} & \textbf{0.972} & \textbf{0.892} & \underline{50.63} & 772.7 & \underline{0.879} & \textbf{0.923} & 0.941 & 0.978 & 0.507 & 0.622 & \textbf{0.279} & \textbf{3.36} & \textbf{0.129} & \textbf{1.000} & \underline{0.959} & 0.476 & \underline{0.459} \\
NeoVerse~\cite{yang2026neoverse}                   & 0.326 & \underline{0.970} & 0.865 & 60.07 & 1019.6 & 0.869 & 0.903 & 0.935 & \underline{0.980} & \textbf{0.522} & \textbf{0.630} & 0.275 & \underline{4.74} & \underline{0.159} & \textbf{1.000} & \textbf{0.968} & 0.480 & \textbf{0.465} \\
\bottomrule
\end{tabular}%
}
\end{table*}

\subsection{Evaluated Methods}
\label{sec:exp:setup}

Two of the seven methods are pose-conditioned and use camera poses but no source geometry.
\textbf{ReCamMaster}~\cite{yan2025recammaster} feeds relative camera poses through a learned camera encoder, and \textbf{ReDirector}~\cite{park2025redirector} encodes the source and target cameras with rotary camera encoding, both on Wan2.1-1.3B~\cite{wan22}.
The other five are geometry-guided and render the source geometry into the target views.
\textbf{TrajectoryCrafter}~\cite{yu2025trajectorycrafter}, \textbf{Gen3C}~\cite{ren2025gen3c}, and \textbf{NeoVerse}~\cite{yang2026neoverse} condition on renders of a dynamic point cloud, a spatiotemporal 3D cache, and 4D Gaussians, respectively.
\textbf{WorldForge}~\cite{song2026worldforge} repaints warped source frames with training-free guidance, and \textbf{Manifold4D}~\cite{mao2026manifold4d} starts denoising from point-cloud renders.
WorldForge, Manifold4D, and NeoVerse build on Wan2.1-14B, TrajectoryCrafter on CogVideoX-5B~\cite{yang2024cogvideox}, and Gen3C on Cosmos-7B~\cite{nvidia2025cosmos}.
All methods receive the same inputs but not the completed subject (details in the supplement).

\subsection{Results}
\label{sec:exp:results}

\paragraph{Quantitative results.}
On the whole benchmark (\cref{tab:benchmark_metrics}), Manifold4D and NeoVerse lead in camera accuracy, recognition, and $R{\cdot}\mathrm{cMaskIoU}$, with $\mathrm{RotErr}$ of $3.4^\circ$ and $4.7^\circ$, $R=0.96$ and $0.97$, and $R{\cdot}\mathrm{cMaskIoU}=0.46$.
The other methods fail in one of two ways.
ReCamMaster, ReDirector, and WorldForge often miss the target trajectory ($\mathrm{RotErr}=12$--$30^\circ$, $\mathrm{TransErr}=0.47$--$0.72$).
Their subjects mostly pass recognition ($R=0.89$--$0.93$) but overlap the target mask less ($\mathrm{cMaskIoU}=0.23$--$0.42$, against $0.48$--$0.50$ for the other four methods).
TrajectoryCrafter and Gen3C follow the trajectory ($\mathrm{RotErr}=5.5$--$5.8^\circ$) but often break the subject ($R=0.53$--$0.62$).
Robots are the hardest of the three main categories to keep recognizable (mean $R=0.77$ over the seven methods, against $0.86$ for humans and $0.82$ for animals).
Neither metric alone covers both failure modes: camera accuracy alone would rank Gen3C and TrajectoryCrafter third and fourth, and object fidelity alone would rank WorldForge third.
Even the best $R{\cdot}\mathrm{cMaskIoU}$ of $0.46$ leaves much room for improvement.
The traditional metrics do not reliably reveal either failure mode.
WorldForge has the largest camera errors but the best FVD, TF, and MS, ReCamMaster has the best FID and the second-best FVD despite $\mathrm{RotErr}=17.0^\circ$, and TrajectoryCrafter ties for the best IQ despite $R=0.53$.

\paragraph{Qualitative results.}
In \cref{fig:case_main}, the target trajectory turns $120^\circ$ around a cow.
ReDirector has the best score in eight of the ten CLIP and VBench columns and WorldForge in the other two, but the user study judges neither correct.
WorldForge barely turns the camera ($\mathrm{RotErr}=54.8^\circ$), and ReDirector turns it but misplaces the cow ($\mathrm{cMaskIoU}=0.41$).
TrajectoryCrafter and Gen3C also turn the camera but deform the cow ($R=0.80$ and $0.71$).
Only Manifold4D and NeoVerse are judged correct, and RetakeBench ranks them first and second.
The supplement shows six more cases.

\section{Benchmark Reliability}
\label{sec:validation}

We test RetakeBench against human judgment (\cref{sec:exp:user_study}) and its pseudo ground-truth target mask against real multi-view video (\cref{sec:val:real}); the supplement also recomputes the camera metrics with a second pose estimator (\cref{app:second_pose}).

\subsection{User Study}
\label{sec:exp:user_study}

\begin{figure}[t]
  \centering
  \includegraphics[width=\linewidth]{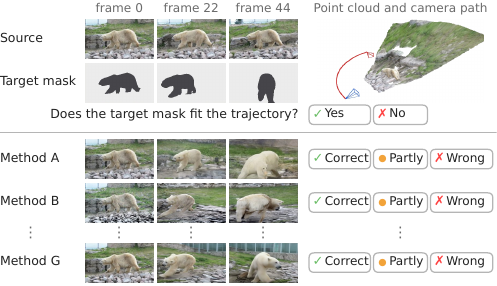}
  \caption{\textbf{User study} (schematic; full page in the supplement). Given the source video, the target mask, and the target trajectory (red), raters check whether the mask fits the trajectory, then judge the seven anonymized methods as correct, partly correct, or wrong.}
  \label{fig:visual_check}
\end{figure}

\paragraph{Setup.}
We run a blind user study on $30$ random cases to check whether RetakeBench agrees with human judgment better than the traditional metrics.
For each case, twenty raters see the source video, the target mask, and the seven generated videos without method names (\cref{fig:visual_check}).
They judge whether the target mask fits the trajectory and then rate each video as correct, partly correct, or wrong (protocol and tests in the supplement).
A video is correct if the camera reaches the target view and the subject stays intact and close to the target mask.
We score these ratings as $2$, $1$, and $0$, average them over the raters, and round the mean to obtain the human rating of each video.
In each case, the RetakeBench ranking orders the methods by their mean rank over $\mathrm{RotErr}$, $\mathrm{TransErr}$, and $R{\cdot}\mathrm{cMaskIoU}$, and the traditional ranking by their mean rank over the ten CLIP and VBench columns.
We check the rating of each top-ranked video and correlate how high each method ranks on average with its mean rating.\looseness=-1

\paragraph{Results.}
The raters judge the target mask to fit the trajectory in $30$ of the $30$ cases.
The video that RetakeBench ranks first is judged correct in $26$ and wrong in $0$ cases, against $10$ and $8$ for the traditional ranking (\cref{tab:visual_check}).
The traditional ranking puts ReDirector, ReCamMaster, or WorldForge first in $22$ cases although they often miss the target trajectory, whereas RetakeBench puts Manifold4D or NeoVerse first in $28$ cases.
Across the seven methods, RetakeBench correlates with the mean rating at Pearson $r=0.93$ and Spearman $\rho=0.86$, against $0.15$ and $-0.11$ for the traditional ranking.
Both gaps, in the top-ranked videos and in $\rho$, are significant (\cref{app:visual_check}).\looseness=-1

\subsection{Real Multi-View Video}
\label{sec:val:real}

\begin{figure}[t]
  \centering
  \captionof{table}{\textbf{Agreement with the user study} on $30$ random cases. Each ranking orders a case's methods by mean rank over ten CLIP and VBench columns (traditional) or RetakeBench metrics. $r$ and $\rho$ correlate each method's negated mean rank and mean rating.}
  \label{tab:visual_check}
  {\small
  \setlength{\tabcolsep}{8pt}
\begin{tabular}{lcccc}
\toprule
 & \multicolumn{2}{c}{\begin{tabular}{@{}c@{}}Human rating of\\the top-ranked video\end{tabular}} & \multicolumn{2}{c}{\begin{tabular}{@{}c@{}}Method\\ranking\end{tabular}} \\
\cmidrule(lr){2-3}\cmidrule(lr){4-5}
Ranking & Correct$\uparrow$ & Wrong$\downarrow$ & $r\uparrow$ & $\rho\uparrow$ \\
\midrule
Traditional & $10$ & $8$ & $0.15$ & $-0.11$ \\
RetakeBench & $26$ & $0$ & $0.93$ & $0.86$ \\
\bottomrule
\end{tabular}\par}
  \vspace{10pt}
  \includegraphics[width=\linewidth]{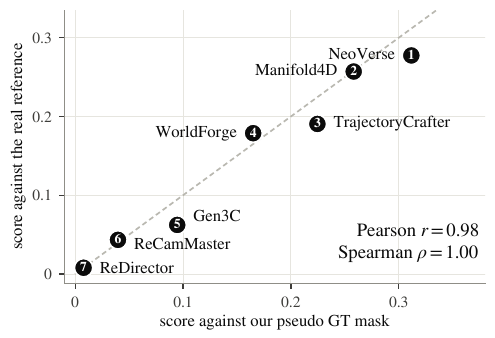}
  \captionof{figure}{\textbf{Method scores under the two references.} Mean hold-frame $R{\cdot}\mathrm{cMaskIoU}$ of each method over the $50$ cases against our pseudo ground-truth mask and against the real reference. Numbers: rank, identical under both references; dashed: equal scores.}
  \label{fig:pferd_scores}
\end{figure}

Object fidelity in RetakeBench is scored against a pseudo ground-truth target mask, because a web video has no real target view.
We validate this choice on real multi-view footage, in which a real camera films the target view.
The method scores against our pseudo ground-truth mask correlate highly with those against the real footage (Pearson $r=0.98$) and rank the seven methods identically (Spearman $\rho=1$; \cref{fig:pferd_scores}); \cref{fig:pferd_case} shows an example.

\paragraph{Setup.}
PFERD~\cite{li2024pferd} records horses with ten synchronized and calibrated static cameras.
As in the benchmark, the source video is a $45$-frame crop of one camera, A, and a virtual target camera orbits the subject; here it turns from A to another camera B over frames $0$--$30$ and stays at B over frames $30$--$44$, the hold frames (\cref{fig:pferd_case}, top).
On the hold frames, the target camera shares the optical center of B, so a homography maps the frames of B exactly to the target view, and SAM~3~\cite{sam3} masks of the horse in these frames form the real reference.
\setcounter{topnumber}{1}%
Fixed rules, which require the horse to be visible and moving and B to lie $90^\circ$--$135^\circ$ in yaw from A, select $50$ cases from four horses.

\paragraph{Protocol.}
The pseudo ground truth comes from the construction pipeline (\cref{sec:data}), and the seven methods run as in \cref{sec:exp} (details in \cref{app:real_details}).
Each of the $350$ videos is scored with the hold-frame $R{\cdot}\mathrm{cMaskIoU}$ (\cref{eq:rcmaskiou}) twice, against our pseudo ground-truth mask and against the real mask.
The criterion, fixed before any method was scored, is a Spearman $\rho\ge0.79$ between the two method rankings and, pooled over all cases, at least $80\%$ of the method pairs within a case in the same order.

\paragraph{Results.}
Both criteria are met.
At the method level, the scores under the two references correlate with Pearson $r=0.98$ and give the same ranking ($\rho=1$; \cref{fig:pferd_scores}), with a one-sided $p=0.0002$ in an exact permutation test over the seven methods.
The agreement also holds for each of the four horses on its own ($\rho\ge0.82$).
At the case level, $764$ of the $910$ method pairs that are untied under both references keep their order ($84.0\%$, pooled over the $50$ cases).

\setcounter{topnumber}{99}%

\section{Conclusion}
\label{sec:conclusion}

We presented RetakeBench to evaluate camera redirection of real dynamic videos under extreme viewpoint changes.
Its training-free pipeline builds pseudo-4D ground truth, on which we measure camera accuracy and object fidelity.
On seven recent methods, these metrics reveal two failure modes that CLIP, FID/FVD, and VBench miss.
Some methods miss the target trajectory, and others follow it but break the subject.
Even the best methods reach an $R{\cdot}\mathrm{cMaskIoU}$ of only $0.46$, so extreme viewpoints remain an open problem.
In a blind user study, RetakeBench agrees with human judgment far better than the traditional metrics.
RetakeBench assumes a single dominant subject, but its training-free construction lets it grow to larger and multi-subject releases at low cost.

\section*{Acknowledgments}
\label{sec:acknowledgments}
This research was supported by the National Artificial Intelligence Research Resource (NAIRR) Pilot under awards NAIRR250199, NAIRR260019, and NAIRR260077; an Amazon Research Award (Spring 2026, Build on Trainium); the AMD University Program's AI \& HPC Cluster; the NVIDIA Academic Grant Program; a Lambda Research Grant; and the Google Cloud Research Credits Program. Additional computational resources were provided by the Delta and DeltaAI systems at the National Center for Supercomputing Applications~(NCSA), University of Illinois Urbana-Champaign, through allocations CIS250012, CIS250816, CIS250864, and CIS251188 from the Advanced Cyberinfrastructure Coordination Ecosystem: Services \& Support (ACCESS) program.

{
    \small
    \bibliographystyle{ieeenat_fullname}
    \bibliography{main}
}

\clearpage
\maketitlesupplementary

\appendix
\crefalias{section}{appendix}
\crefalias{subsection}{appendix}
\crefalias{figure}{suppfigure}
\crefalias{table}{supptable}
\crefalias{equation}{suppequation}
\renewcommand{\suppprefix}{}
\setcounter{figure}{0}
\setcounter{table}{0}
\renewcommand{\thefigure}{S\arabic{figure}}
\renewcommand{\thetable}{S\arabic{table}}
\renewcommand{\theHfigure}{S\arabic{figure}}
\renewcommand{\theHtable}{S\arabic{table}}
\setcounter{equation}{0}
\renewcommand{\theequation}{S\arabic{equation}}
\renewcommand{\theHequation}{S\arabic{equation}}
\makeatletter
\setlength{\@dblfptop}{0pt}
\setlength{\@dblfpbot}{0pt plus 1fil}
\makeatother

\makeatletter
\def\numberline#1\hskip -1em.~{\hb@xt@\@tempdima{#1.\hfil}}
\renewcommand*\l@section[2]{\addvspace{0.2em}\@dottedtocline{1}{0em}{1.6em}{\textbf{#1}}{#2}}
\renewcommand*\l@subsection{\@dottedtocline{2}{1.6em}{2.2em}}
\makeatother
\addtocontents{toc}{\protect\setcounter{tocdepth}{2}}  %
\hypersetup{linktoc=none}  %
\tableofcontents

\section{Benchmark Reliability}
\label{app:reliability}

\subsection{Real Multi-View Video}
\label{app:real_details}

Details of the real multi-view validation in \cref{sec:val:real} of the main paper.
The pseudo ground truth of each PFERD case uses SAM~3~\cite{sam3} for the source mask and excludes the horse handler from the background.
The seven methods run with the configurations of the main experiments; Gen3C receives a per-frame camera path, since its arc parameters cannot express the hold.
\Cref{fig:pferd_case} shows a case.

\newcommand{\pferdlabel}[1]{\parbox[c]{0.115\linewidth}{\raggedleft #1}}
\definecolor{pferdreal}{HTML}{EB6834}
\definecolor{pferdours}{HTML}{2A78D6}
\definecolor{pferdgen}{HTML}{C99700}

\begin{figure*}[t]
  \centering
  \scriptsize
  \includegraphics[width=0.6\linewidth]{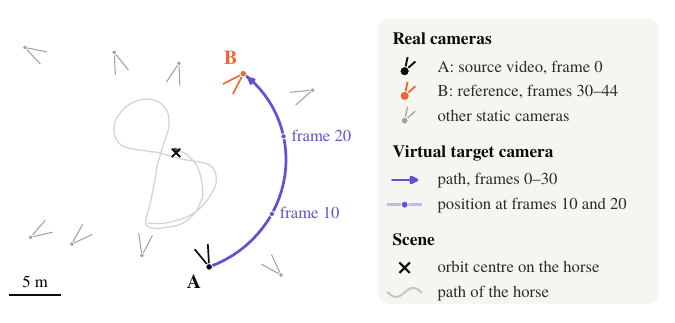}\\[3pt]
  \setlength{\tabcolsep}{2pt}
  \begin{tabular}{@{}crcc@{}}
 & & \makebox[0.73\linewidth]{\makebox[0.1197\linewidth]{Frame 0}\hfill\makebox[0.1197\linewidth]{Frame 10}\hfill\makebox[0.1197\linewidth]{Frame 20}\hfill\makebox[0.1197\linewidth]{Frame 30 (at B)}\hfill\makebox[0.1197\linewidth]{Frame 37 (at B)}\hfill\makebox[0.1197\linewidth]{Frame 44 (at B)}} & Pseudo / real \\[1pt]
\smash{\raisebox{-\dimexpr0.0347\linewidth+0.75pt\relax}{\color{pferdreal}\rotatebox[origin=c]{90}{\textbf{Real}}\hspace{2pt}\rule[-\dimexpr0.0695\linewidth+-1.75pt\relax]{1.2pt}{\dimexpr0.1390\linewidth+-3.50pt\relax}}} & \pferdlabel{Source video\\(camera A)} & \raisebox{-.5\height}{\includegraphics[width=0.73\linewidth]{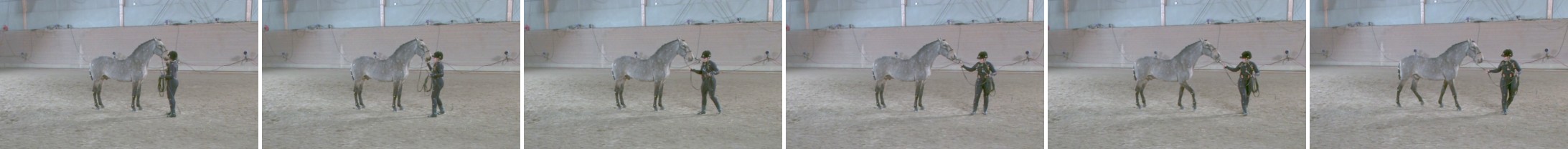}} &  \\[1.5pt]
 & \pferdlabel{Reference\\(camera B)} & \raisebox{-.5\height}{\includegraphics[width=0.73\linewidth]{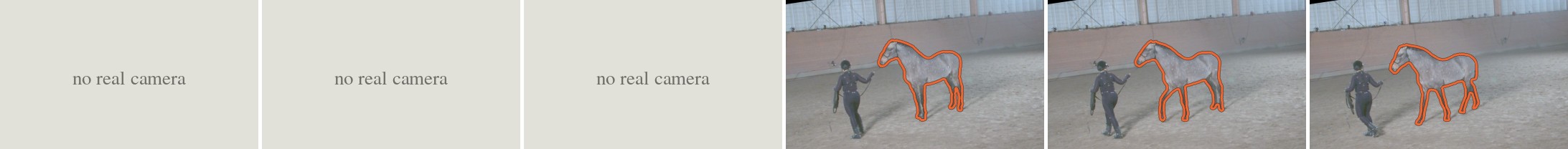}} &  \\[6pt]
\smash{\raisebox{-0pt}{\color{pferdours}\rotatebox[origin=c]{90}{\textbf{Ours}}\hspace{2pt}\rule[-\dimexpr0.0347\linewidth+-2.50pt\relax]{1.2pt}{\dimexpr0.0695\linewidth+-5.00pt\relax}}} & \pferdlabel{Pseudo GT mask} & \raisebox{-.5\height}{\includegraphics[width=0.73\linewidth]{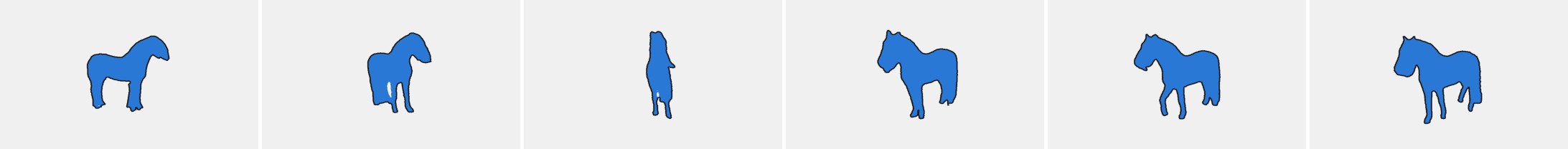}} &  \\[6pt]
 & \pferdlabel{NeoVerse} & \raisebox{-.5\height}{\includegraphics[width=0.73\linewidth]{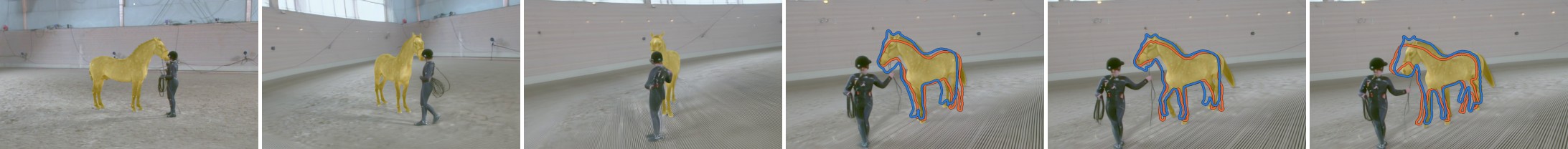}} & 0.648 / 0.628 \\[1.5pt]
 & \pferdlabel{Manifold4D} & \raisebox{-.5\height}{\includegraphics[width=0.73\linewidth]{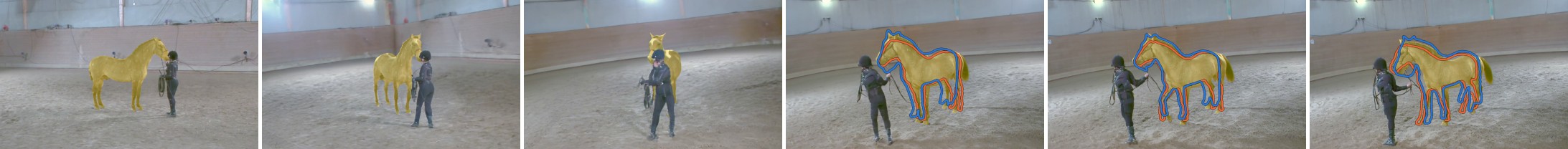}} & 0.636 / 0.624 \\[1.5pt]
 & \pferdlabel{TrajectoryCrafter} & \raisebox{-.5\height}{\includegraphics[width=0.73\linewidth]{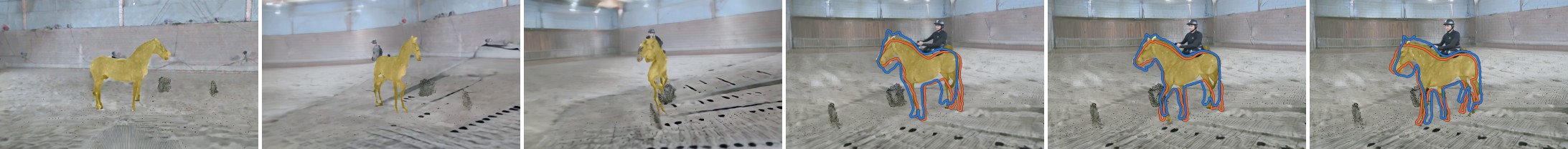}} & 0.132 / 0.132 \\[1.5pt]
\smash{\raisebox{-0pt}{\color{pferdgen}\rotatebox[origin=c]{90}{\textbf{Generated}}\hspace{2pt}\rule[-\dimexpr0.2432\linewidth+2.00pt\relax]{1.2pt}{\dimexpr0.4864\linewidth+4.00pt\relax}}} & \pferdlabel{WorldForge} & \raisebox{-.5\height}{\includegraphics[width=0.73\linewidth]{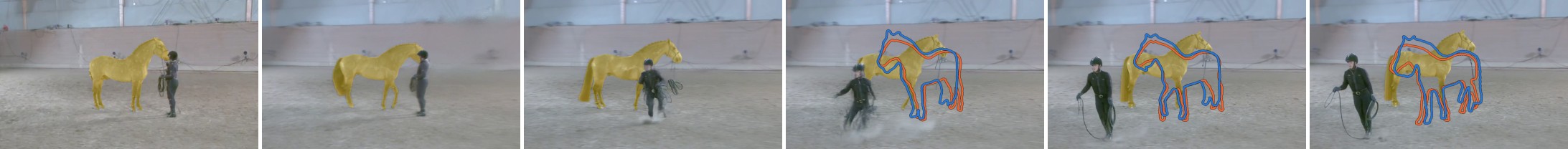}} & 0.254 / 0.225 \\[1.5pt]
 & \pferdlabel{Gen3C} & \raisebox{-.5\height}{\includegraphics[width=0.73\linewidth]{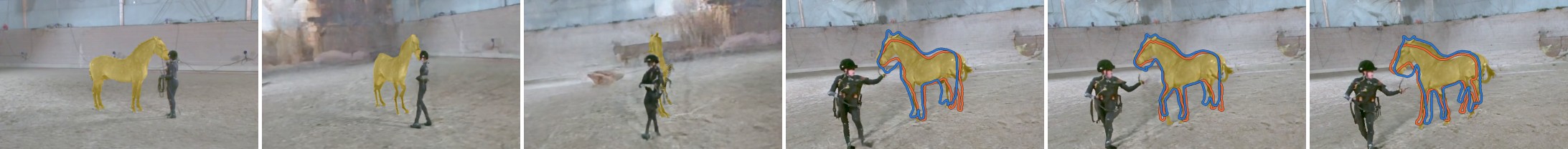}} & 0.271 / 0.257 \\[1.5pt]
 & \pferdlabel{ReCamMaster} & \raisebox{-.5\height}{\includegraphics[width=0.73\linewidth]{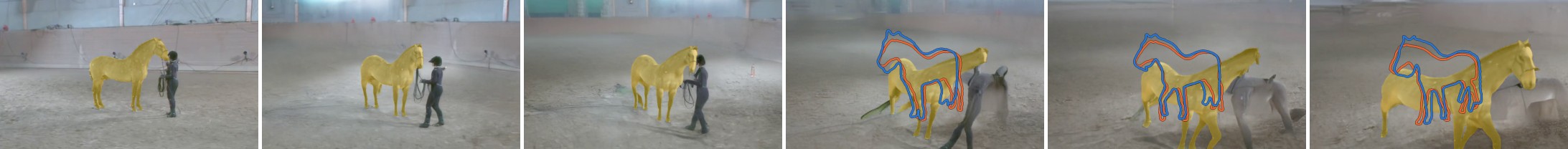}} & 0.063 / 0.050 \\[1.5pt]
 & \pferdlabel{ReDirector} & \raisebox{-.5\height}{\includegraphics[width=0.73\linewidth]{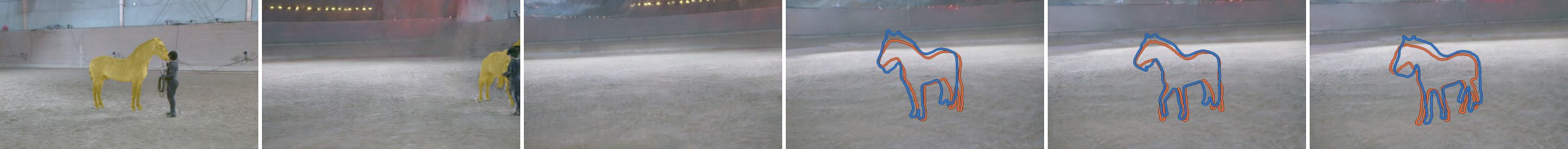}} & 0.000 / 0.000 \\[1.5pt]
  \end{tabular}
  \caption{\textbf{A PFERD case} (Horse~4, yaw $123^\circ$). \textbf{Top:} the real cameras and the virtual target camera. \textbf{Bottom:} \emph{real}: the source video from camera A and the reference from camera B, warped to the target view, with its mask (orange) on the hold frames; \emph{ours}: the pseudo ground-truth mask (blue); \emph{generated}: the seven methods with their masks (yellow) and, on the hold frames, both reference masks. \textbf{Right:} hold-frame $R{\cdot}\mathrm{cMaskIoU}$ against our pseudo ground-truth mask / the real reference; a low score with a well-placed mask means that recognition rejects the subject in many frames (a melted horse).}
  \label{fig:pferd_case}
\end{figure*}

\subsection{Second Pose Estimator}
\label{app:second_pose}

\begin{figure}[t]
  \centering
  \includegraphics[width=\linewidth]{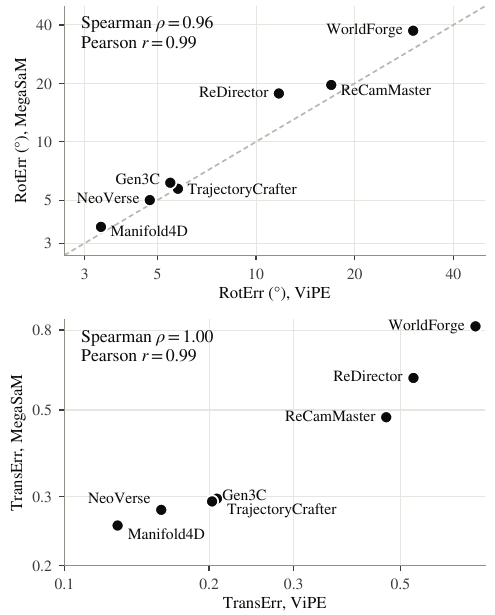}
  \caption{\textbf{Method means under the two pose estimators} over the $83$ cases, on log axes. Dashed: equal values. Each estimator anchors $\mathrm{TransErr}$ with its own depth (\cref{eq:scale_anchor}), so the $\mathrm{TransErr}$ panel compares the order of the methods.}
  \label{fig:megasam_scores}
\end{figure}

ViPE~\cite{huang2025vipe} reconstructs the source videos and also recovers the camera of each generated video (\cref{sec:eval:traj} of the main paper).
To verify that the camera metrics do not depend on this choice, we recompute them with a second, independent pose estimator.
The two estimators rank the seven methods alike (\cref{fig:megasam_scores}), and ViPE gives no advantage to the methods that receive its geometry.

\paragraph{Setup.}
MegaSaM~\cite{li2025megasam}, which has its own depth priors and tracking network, recovers the cameras of all $581$ generated videos of the $83$ cases in its default configuration.
$\mathrm{RotErr}$ and $\mathrm{TransErr}$ (\cref{eq:roterr,eq:transerr} of the main paper) are computed as for ViPE, with the MegaSaM depth of the first generated frame as $\widehat{d}_1$ and the released first-frame background mask as $\Omega$ in the scale anchor (\cref{eq:scale_anchor}).

\paragraph{Results.}
The two estimators give the same method ranking for $\mathrm{TransErr}$ (Spearman $\rho=1$; \cref{fig:megasam_scores}) and nearly the same for $\mathrm{RotErr}$ ($\rho=0.96$).
The method means correlate with Pearson $r=0.99$ for both $\mathrm{RotErr}$ and $\mathrm{TransErr}$.
The five geometry-guided methods receive ViPE geometry (\cref{app:baselines}), yet ViPE does not favor them: once their high ViPE ranks are taken into account, they do not lose rank under MegaSaM.

\section{Construction Details}
\label{app:construction}

\paragraph{Background reconstruction.}
ViPE~\cite{huang2025vipe} runs in its \texttt{lyra} configuration, which combines MoGe~\cite{wang2024moge} depth with Video Depth Anything~\cite{chen2025video}.
We keep the intrinsics fixed to their GeoCalib~\cite{veicht2024geocalib} estimate and use seed $23$.

\paragraph{Foreground-background alignment.}
Correspondences use eroded subject-mask pixels and exclude depth edges, low-confidence points, and outliers.
For every frame, the scale matches the height of the point sets, with a horizontal factor for their width-to-height ratio, and the translation aligns their bottom, horizontal center, and nearest depth.
Over time, the horizontal factor and the translation are smoothed by averaging forward and backward constant-velocity Kalman filters.\looseness=-1

\paragraph{Trajectories.}
The arc orbits a point on the source optical axis whose distance from the source camera is the depth of the first-frame center pixel times a radius scale.
Yaw, pitch, roll, and the radius scale specify the arc.

\section{Dataset Statistics}
\label{app:dataset_statistics}

\begin{figure*}[t]
    \centering
    \includegraphics[width=\linewidth]{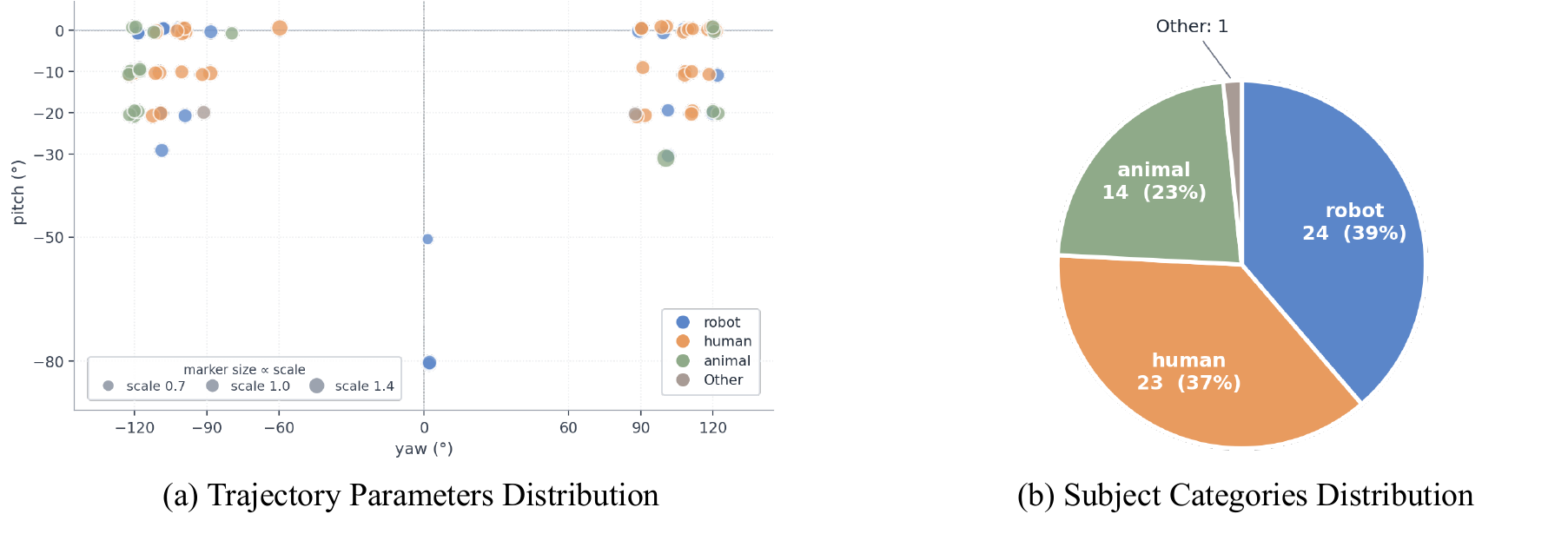}
    \caption{\textbf{Dataset statistics.} \textbf{(a)} Yaw and pitch of the retained target trajectories. Each point is one case; color denotes the subject family (robot, human, animal, other) and marker size grows with the radius scale ($0.6$ to $1.8$, with $1.0$ for $53$ of the $83$ cases). \textbf{(b)} Source videos per subject family: robot $24$ ($39\%$), human $23$ ($37\%$), animal $14$ ($23\%$), and other $1$ ($2\%$); the $62$ source videos yield the $83$ cases.}
    \label{fig:app_data_distribution}
\end{figure*}

\Cref{fig:app_data_distribution} summarizes the retained cases: yaw values concentrate between $\pm 90^{\circ}$ and $\pm 120^{\circ}$ with pitch mostly in $[-30^{\circ}, 0^{\circ}]$, and the $62$ source videos comprise $24$ robot, $23$ human, $14$ animal, and $1$ other video (a mechanical gear).

\section{Safety Filtering and Release}
\label{app:safety}

We exclude every case whose subject is a minor; all benchmark results in the paper are computed on the $83$ retained cases.
The benchmark and code are publicly available; the source videos are released as PNG frames for non-commercial research only.\looseness=-1

\section{Scale Anchoring}
\label{app:scale_anchor}

Every target trajectory starts at the source camera, so the first generated frame and the first source frame should show the same static background.
We therefore estimate the ratio between the unit of the recovered camera positions and the unit of the 4D scene from their first-frame depths,
\begin{equation}
    s = \operatorname*{median}_{p\in\Omega} \frac{\widehat{d}_1(p)}{d_1(p)},
    \label{eq:scale_anchor}
\end{equation}
where $\widehat{d}_1$ and $d_1$ are the ViPE depths of the first generated and source frames.
$\Omega$ contains the first-frame background pixels of both videos.
It excludes the subject, other detected objects, and sky, and we release its source-video part with the benchmark.
We divide the recovered camera positions by $s$ before computing errors.
Unlike a similarity fit between the trajectories, $s$ does not depend on them, so a method that moves too little or too far is still penalized.

\section{Qwen3-VL Subject-Recognition Prompt}
\label{app:recognition_prompt}

\begin{figure*}[t]
    \centering
    \includegraphics[width=\linewidth]{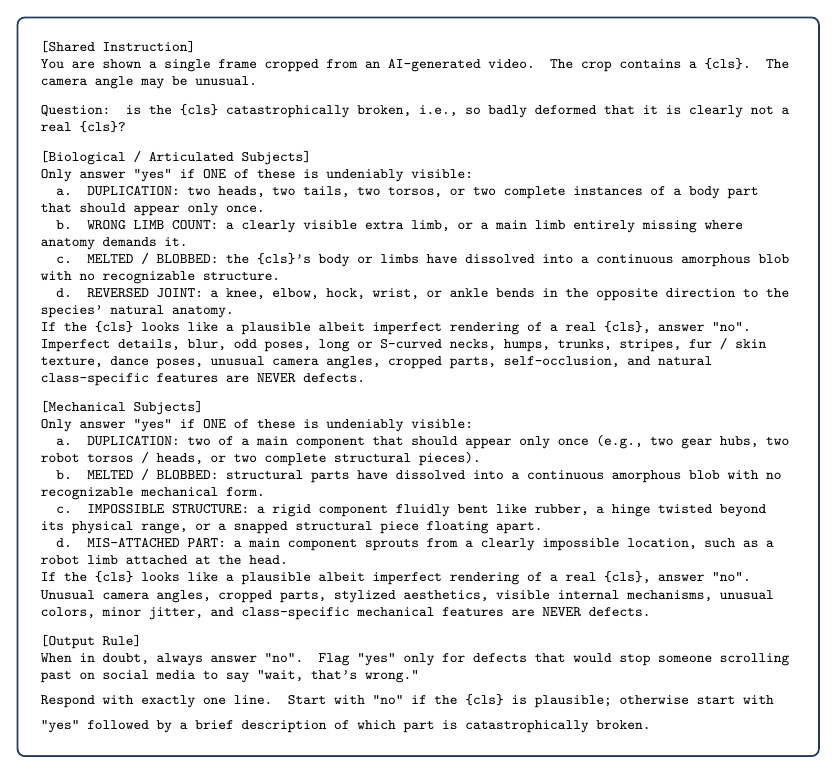}
    \caption{\textbf{Qwen3-VL recognition prompt} (condensed). \texttt{\{cls\}} is the subject class of the case. A catastrophic defect makes the frame unrecognized; plausible but imperfect renderings pass.}
    \label{fig:app_recognition_prompt}
\end{figure*}

The subject-recognition component in \cref{sec:eval:subject} of the main paper uses Qwen3-VL-32B~\cite{bai2025qwen3} as a binary judge: given a cropped generated frame and a subject class \texttt{\{cls\}}, the judge decides whether the subject is catastrophically broken (e.g., duplicated parts, extra or missing limbs, a body melted into a blob, or reversed joints). \Cref{fig:app_recognition_prompt} shows a condensed version of the prompt, which has separate defect lists for biological or articulated subjects and for mechanical subjects; the textual response is parsed into a binary decision. We use the judge zero-shot, without fine-tuning on defect examples, which can erode the general visual abilities of a large multimodal model~\cite{zhu2025teachlmm}.

\section{Method Adaptation}
\label{app:baselines}

All methods receive the $45$-frame source video (PNG frames) and the target trajectory, and each runs once per case with a fixed configuration. We change only the input format and, for the geometry-guided methods, the geometry source: they use the ViPE depth, poses, and intrinsics of the benchmark instead of their own reconstruction. This geometry covers only the surfaces visible in the source video, so no method receives the completed subject.
\begin{itemize}
\item \textbf{ReCamMaster}~\cite{yan2025recammaster}: the target poses relative to the first frame are interpolated from $45$ to $81$ frames (Slerp for rotations, linear for translations) and subsampled to the $21$ latent frames of its camera encoder; translations are multiplied by the per-video MoGe-2 factor. Seed $0$, $30$ steps, CFG $5$.
\item \textbf{ReDirector}~\cite{park2025redirector}: source cameras from the benchmark ViPE reconstruction instead of its bundled ViPE run, target cameras from the trajectory, both relative to the first frame; translations are multiplied by the per-video MoGe-2 factor.
\item \textbf{TrajectoryCrafter}~\cite{yu2025trajectorycrafter}: renders the benchmark ViPE point cloud (background and per-frame subject points) with the target extrinsics and intrinsics, replacing its DepthCrafter~\cite{hu2025depthcrafter} front-end.
\item \textbf{Gen3C}~\cite{ren2025gen3c}: ViPE depth, poses, and intrinsics feed its dynamic-video 3D cache; the arc is passed through Gen3C's native yaw/pitch/roll/scale parameters with the benchmark's center-depth rule.
\item \textbf{WorldForge}~\cite{song2026worldforge}: its 4D mode with ViPE depth and intrinsics instead of DepthCrafter, and the exact per-frame relative pose from the source camera to the target camera instead of its direction/degree presets; $18$ guidance steps.
\item \textbf{Manifold4D}~\cite{mao2026manifold4d}: ViPE depth, poses, and intrinsics instead of VGGT-Omega, with per-frame target cameras relative to the first frame; $50$ steps.
\item \textbf{NeoVerse}~\cite{yang2026neoverse}: 4D Gaussians built from ViPE depth, poses, and intrinsics in place of its feed-forward reconstructor, with per-frame target cameras in global mode.
\end{itemize}
ReCamMaster and ReDirector expect metric camera positions, so their translations are multiplied by a per-video metric factor, the median ratio of MoGe-2~\cite{wang2025moge2} depth to ViPE depth on subject pixels in frames $0$, $22$, and $44$; the target rotations are passed unchanged. Methods that render the benchmark geometry need no conversion because the target trajectory and the geometry share one unit.

\section{Results by Subject Category}
\label{app:categories}

\Cref{tab:app_categories} splits the results of \cref{tab:benchmark_metrics} of the main paper by the subject category of the source video.
In each of the three main categories, Manifold4D and NeoVerse occupy the top two positions in $\mathrm{RotErr}$, $\mathrm{TransErr}$, and $R{\cdot}\mathrm{cMaskIoU}$, except that TrajectoryCrafter is second in $\mathrm{RotErr}$ on humans, and the method ranking of each metric correlates with that on all $83$ cases at Spearman $\rho=0.79$--$1.00$.

\begin{table*}[t]
\centering
\caption{\textbf{Results by subject category.} Means over the cases of each category; the $2$ cases of the other category are left out. \textbf{Bold} and \underline{underline} mark the best and second best in each column. Last row: Spearman $\rho$ between the method ranking within the category and that on all $83$ cases. $\mathrm{cIoU}$ abbreviates $\mathrm{cMaskIoU}$.}
\label{tab:app_categories}
\small
\setlength{\tabcolsep}{5pt}
\begin{tabular}{l ccc ccc ccc}
\toprule
 & \multicolumn{3}{c}{Human ($39$ cases)} & \multicolumn{3}{c}{Robot ($25$ cases)} & \multicolumn{3}{c}{Animal ($17$ cases)} \\
\cmidrule(lr){2-4}\cmidrule(lr){5-7}\cmidrule(lr){8-10}
Method & RotErr$\downarrow$ & TransErr$\downarrow$ & $R{\cdot}\mathrm{cIoU}\uparrow$ & RotErr$\downarrow$ & TransErr$\downarrow$ & $R{\cdot}\mathrm{cIoU}\uparrow$ & RotErr$\downarrow$ & TransErr$\downarrow$ & $R{\cdot}\mathrm{cIoU}\uparrow$ \\
\midrule
ReDirector         & 12.53 & 0.659 & 0.147 & 8.31 & 0.371 & 0.231 & 14.90 & 0.409 & 0.356 \\
TrajectoryCrafter  & \underline{4.47} & 0.176 & 0.268 & 4.38 & 0.183 & 0.199 & 11.01 & 0.322 & 0.261 \\
ReCamMaster        & 21.11 & 0.558 & 0.278 & 12.64 & 0.364 & 0.248 & 14.40 & 0.368 & 0.297 \\
Gen3C              & 5.22 & 0.197 & 0.281 & 4.14 & 0.198 & 0.255 & 8.21 & 0.228 & 0.349 \\
WorldForge         & 25.77 & 0.697 & 0.373 & 26.73 & 0.662 & 0.348 & 47.54 & 0.889 & 0.379 \\
Manifold4D         & \textbf{3.38} & \textbf{0.130} & \textbf{0.449} & \textbf{2.33} & \textbf{0.119} & \textbf{0.465} & \textbf{4.91} & \textbf{0.133} & \underline{0.444} \\
NeoVerse           & 4.74 & \underline{0.173} & \underline{0.443} & \underline{3.19} & \underline{0.135} & \underline{0.439} & \underline{7.25} & \underline{0.163} & \textbf{0.531} \\
\midrule
$\rho$ with all cases & $0.89$ & $0.96$ & $0.96$ & $1.00$ & $0.96$ & $0.93$ & $0.96$ & $1.00$ & $0.79$ \\
\bottomrule
\end{tabular}
\end{table*}

\section{User Study Protocol}
\label{app:visual_check}

\begin{figure*}[!tp]
  \centering
  \includegraphics[width=\linewidth]{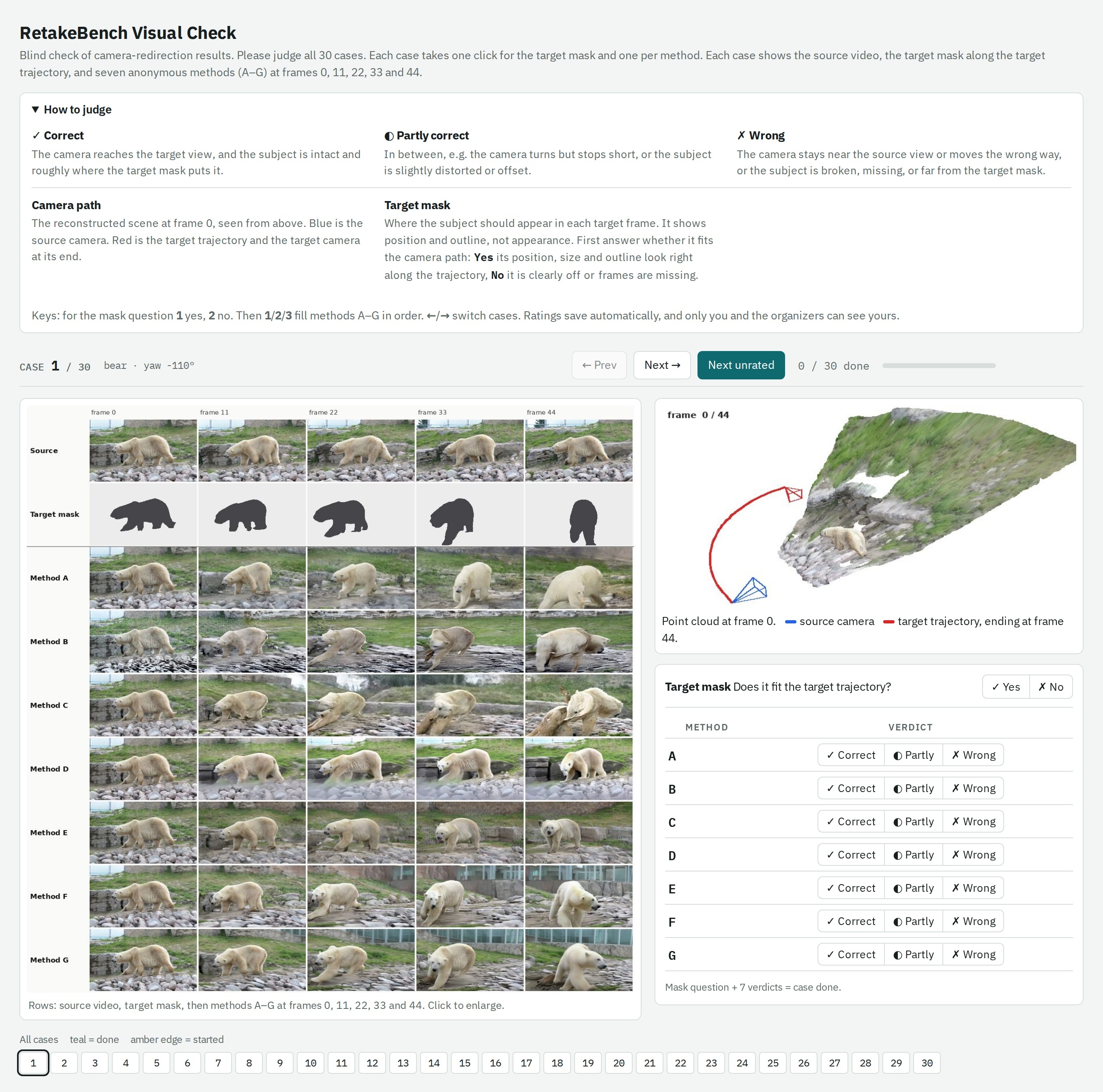}
  \caption{\textbf{User study page} for one case. \textbf{Top.} Instructions with the three ratings and the two references. \textbf{Left.} The contact sheet with the source video, the pseudo ground-truth target mask, and the seven methods under shuffled letters at frames $0$, $11$, $22$, $33$, and $44$. \textbf{Right.} The point cloud at frame~$0$ with the source camera (blue) and the target trajectory (red), the mask question, and one rating per method. \textbf{Bottom.} Navigation over the $30$ cases.}
  \label{fig:app_visual_check}
\end{figure*}

\paragraph{Cases.}
We sampled $30$ of the $83$ cases at random, stratified by subject category in proportion to the benchmark ($14$ human, $9$ robot, $6$ animal, and $1$ other case).

\paragraph{Interface.}
\Cref{fig:app_visual_check} shows the rating page for one case.
A contact sheet shows frames $0$, $11$, $22$, $33$, and $44$ of the source video, of the pseudo ground-truth target mask, and of the seven generated videos.
The methods appear under the letters A--G, which are shuffled independently for each case, and no metric scores are shown.
The mapping from letters to methods is not part of the page.
Next to the contact sheet, the point cloud at frame~$0$ shows the source camera in blue and the target trajectory in red.

\paragraph{Questions.}
Raters first answer whether the target mask fits the target trajectory (yes or no), that is, whether its position, size, and outline look right along the trajectory given the camera path.
They then give each method one of three ratings.
A video is \emph{correct} if the camera reaches the target view and the subject is intact and roughly where the target mask puts it.
It is \emph{wrong} if the camera stays near the source view or moves the wrong way, or if the subject is broken, missing, or far from the target mask.
It is \emph{partly correct} otherwise, for example if the camera turns but stops short or the subject is slightly distorted or offset.
A case is complete after the mask answer and seven ratings.

\paragraph{Raters.}
Twenty human raters took part with informed consent, under a protocol approved by our institutional review board.
Each rater judged all $30$ cases independently.
We map correct, partly correct, and wrong to $2$, $1$, and $0$, average them over the raters, and round to the nearest rating, with halves rounded to partly correct.
The target mask was judged to fit the trajectory in $30$ of the $30$ cases.

\paragraph{Ratings in the case figures.}
\Cref{fig:metric_failure,fig:case_main} of the main paper and \cref{fig:app_dancer46,fig:app_wolf,fig:app_elephant,fig:app_robot_jylMk,fig:app_dancer5Cvw,fig:app_robot_QZs6} show a visual-check rating for each method with the same three ratings.
The six cases of \cref{fig:metric_failure} and \cref{fig:app_dancer46,fig:app_wolf,fig:app_elephant,fig:app_robot_jylMk,fig:app_robot_QZs6} are not among the $30$ cases; the authors and lab members rated them, and they are not used in \cref{tab:visual_check} of the main paper.

\paragraph{Source format.}
The quantitative results in this paper use PNG source frames, the format we release.
The exceptions are the user study and the case figures (\cref{fig:metric_failure,fig:case_main} of the main paper and \cref{app:per_case_extras}), whose videos were generated from H.264-compressed versions of the same clips.

\paragraph{Agreement statistics.}
For \cref{tab:visual_check} of the main paper, each ranking orders the seven methods of a case by their mean rank over its metrics, the ten CLIP and VBench columns for the traditional ranking or $\mathrm{RotErr}$, $\mathrm{TransErr}$, and $R{\cdot}\mathrm{cMaskIoU}$ for RetakeBench, where tied values share the average rank.
The top-ranked video of a case is the video of the method with the lowest mean rank, and its human rating is the rounded mean rating above.
Ties for first place are broken by the higher $R{\cdot}\mathrm{cMaskIoU}$.
For the method ranking, we average the mean rank of each method over the $30$ cases and its rating score over all raters and cases, and compute Pearson's $r$ and Spearman's $\rho$ over the seven methods between the two, with the sign of the mean rank flipped so that positive values mean agreement.
Both rankings are evaluated on the same $30$ cases, so we use paired tests.
For the top-ranked video, an exact McNemar test compares the cases in which only one of the two rankings picks a correct video, and likewise for a wrong video.
The top-ranked video is judged correct for RetakeBench but not for the traditional ranking in $17$ cases, and the reverse holds in $1$ case ($p<0.001$).
It is judged wrong only for the traditional ranking in $8$ cases and only for RetakeBench in $0$ cases ($p=0.008$).
For the method ranking, we resample the $30$ cases with replacement $10{,}000$ times, recompute $\rho$ for both rankings, and take twice the share of resamples in which the RetakeBench $\rho$ does not exceed the traditional $\rho$ as the $p$-value ($p=0.001$, $95\%$ interval of the gap $[0.46, 1.36]$).

\section{Compute Resources}
\label{app:compute}

The construction and all runs with PNG input used nodes with $8 \times$ NVIDIA A100-SXM4-80GB GPUs.

\paragraph{4D-reconstruction pipeline.}
The one-time construction (\cref{sec:data} of the main paper) takes roughly $40$ A100-hours on the $83$ retained cases, dominated by foreground completion (SV4D~2.0~\cite{yao2025sv4d} pseudo multi-view synthesis and VGGT-1B~\cite{wang2025vggt} point-map prediction), background reconstruction (ViPE~\cite{huang2025vipe} \texttt{lyra} configuration), and target-view synthesis with Wan2.2 VACE~\cite{wan22,jiang2025vace}. Per-stage wall times on $8$ GPUs: $5$\,min for source-RGB caching, $5$\,min for SAM source-mask sharding, and $5$\,h for the reconstruction-render-refine loop.\looseness=-1

\paragraph{Method inference.}
Average generation times are $\sim$3\,min/case for TrajectoryCrafter~\cite{yu2025trajectorycrafter}, $\sim$15\,min/case for Gen3C~\cite{ren2025gen3c}, $\sim$5.5\,min/case for ReCamMaster~\cite{yan2025recammaster}, $\sim$4.5\,min/case for ReDirector~\cite{park2025redirector}, $\sim$14\,min/case for WorldForge~\cite{song2026worldforge}, $\sim$22\,min/case for Manifold4D~\cite{mao2026manifold4d}, and under $1$\,min/case for NeoVerse~\cite{yang2026neoverse}.

\paragraph{Metric evaluation.}
Evaluating one method on the $83$ cases takes $\sim$40\,min on one $8 \times$ A100 node ($\sim$5 GPU-hours by job accounting). About $30$\,min go to the SAM~3~\cite{sam3} subject masks and the ViPE~\cite{huang2025vipe} camera recovery, dominated by ViPE ($\sim$2\,min per video), while the CLIP and VBench columns run alongside on two of the GPUs; subject recognition with Qwen3-VL-32B~\cite{bai2025qwen3} in $4$-bit quantization adds $\sim$10\,min.

\newpage%
\paragraph{Aggregate budget.}
All benchmark results in the paper take about $120$ GPU-hours on top of the one-time $\sim$40 A100-hour construction, excluding preliminary runs and the real multi-view validation. By job accounting, generating the seven methods took $88$ GPU-hours and evaluating them $35$ GPU-hours.\looseness=-1

\section{Future Directions}
\label{app:future}

The construction of RetakeBench is training-free, so the benchmark can keep growing after this release, and later releases could also support settings beyond one-shot evaluation.
For example, a model adapted to each new release would have to learn new subject categories and trajectories without forgetting earlier ones, which is the setting of class-incremental learning~\cite{liu2020mnemonics,liu2021adaptive,liu2021rmm,luo2023class,duan2023prompt,Liu2023Online,liu2024wakening} and of its extensions to detection~\cite{Liu2023Continual} and segmentation~\cite{zhang2023continual}.
Streaming generation is another such setting: a model that renders the retake frame by frame knows the whole target trajectory in advance, so following the camera becomes an online decision problem with predictions, in which each frame should match its target view while changing smoothly from the previous one~\cite{li2019online,li2020online,li2020leveraging}, possibly under constraints such as keeping the subject in view~\cite{li2021online}.

\section{Additional Per-Case Comparisons}
\label{app:per_case_extras}

\begin{figure*}[tp]
  \centering
  \includegraphics[width=\linewidth]{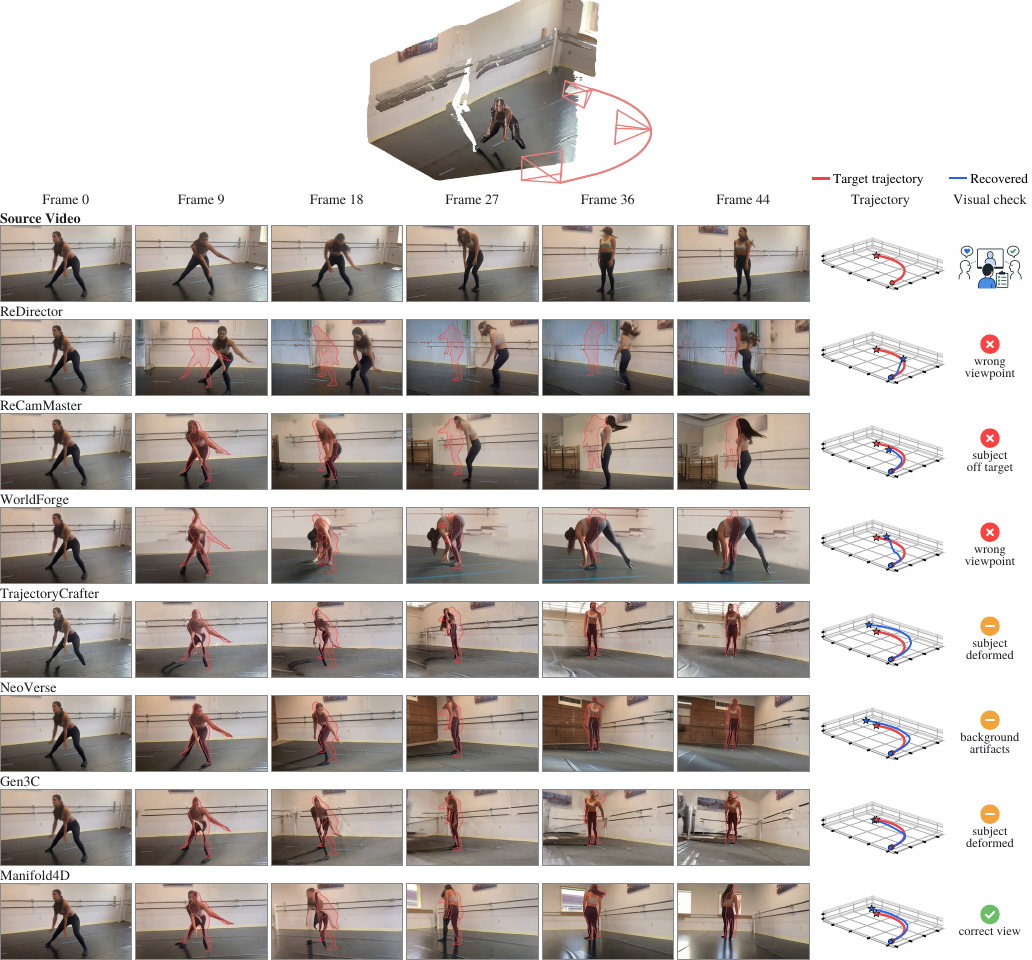}

  \vspace{4pt}

  \scriptsize
  \setlength{\tabcolsep}{2.2pt}
  \renewcommand{\arraystretch}{0.92}
  \resizebox{\linewidth}{!}{%
\begin{tabular}{l ccc ccccccc | cc cccc}
\toprule
 & \multicolumn{10}{c}{Traditional metrics} & \multicolumn{6}{c}{RetakeBench metrics} \\
\cmidrule(lr){2-11} \cmidrule(lr){12-17}
 & \multicolumn{3}{c}{CLIP $\uparrow$} & \multicolumn{7}{c}{VBench $\uparrow$} & \multicolumn{2}{c}{Camera acc. $\downarrow$} & \multicolumn{4}{c}{Object fidelity $\uparrow$} \\
\cmidrule(lr){2-4} \cmidrule(lr){5-11} \cmidrule(lr){12-13} \cmidrule(lr){14-17}
Method & T & F & V & SC & BG & TF & MS & AQ & IQ & OC & RotErr & TransErr & $D$ & $R$ & $\mathrm{cIoU}$ & $R{\cdot}\mathrm{cIoU}$ \\
\midrule
ReDirector & \textbf{0.334} & \underline{0.975} & 0.879 & \textbf{0.922} & 0.925 & 0.968 & \textbf{0.991} & 0.444 & 0.521 & \underline{0.261} & 10.84 & 0.622 & \textbf{1.000} & \textbf{1.000} & 0.058 & 0.058  \\
ReCamMaster & \textbf{0.334} & 0.969 & \underline{0.898} & \underline{0.908} & \textbf{0.926} & \underline{0.971} & 0.989 & \textbf{0.497} & 0.583 & 0.257 & 13.36 & 0.352 & \textbf{1.000} & \textbf{1.000} & 0.290 & 0.290  \\
WorldForge & 0.328 & 0.966 & 0.818 & 0.835 & 0.904 & \textbf{0.975} & 0.990 & 0.447 & 0.563 & \textbf{0.272} & 15.30 & 0.355 & \textbf{1.000} & 0.956 & 0.394 & 0.377  \\
TrajectoryCrafter & 0.314 & 0.958 & 0.835 & 0.863 & 0.895 & 0.966 & 0.986 & 0.444 & \underline{0.608} & 0.249 & 5.13 & 0.238 & \textbf{1.000} & 0.533 & \textbf{0.575} & 0.307  \\
NeoVerse & 0.324 & \textbf{0.977} & 0.886 & 0.882 & 0.900 & 0.968 & \textbf{0.991} & \underline{0.467} & \textbf{0.644} & 0.254 & 4.71 & 0.268 & \textbf{1.000} & \textbf{1.000} & \underline{0.572} & \textbf{0.572}  \\
Gen3C & 0.307 & 0.957 & 0.847 & 0.879 & 0.916 & 0.969 & 0.990 & 0.464 & 0.580 & 0.257 & \textbf{2.18} & \textbf{0.101} & \textbf{1.000} & 0.556 & 0.545 & 0.303  \\
Manifold4D & 0.324 & 0.974 & \textbf{0.908} & 0.904 & \textbf{0.926} & 0.968 & 0.989 & 0.445 & 0.555 & 0.250 & \underline{3.21} & \underline{0.170} & \textbf{1.000} & 0.867 & 0.538 & \underline{0.466}  \\
\bottomrule
\end{tabular}%
  }
  \caption{\textbf{Dancer case 1} (yaw $110^\circ$, roll $-10^\circ$, radius scale $1.3$). The traditional mean rank prefers ReCamMaster, which keeps the dancer plausible ($R=1.000$) but off target ($\mathrm{cIoU}=0.290$). Gen3C has the lowest camera errors ($\mathrm{RotErr}=2.18^\circ$) but deforms the dancer ($R=0.556$). Manifold4D is the only video judged correct and ranks first on RetakeBench ($\mathrm{RotErr}=3.21^\circ$, $R{\cdot}\mathrm{cIoU}=0.466$).}
  \label{fig:app_dancer46}
\end{figure*}

\begin{figure*}[tp]
  \centering
  \includegraphics[width=\linewidth]{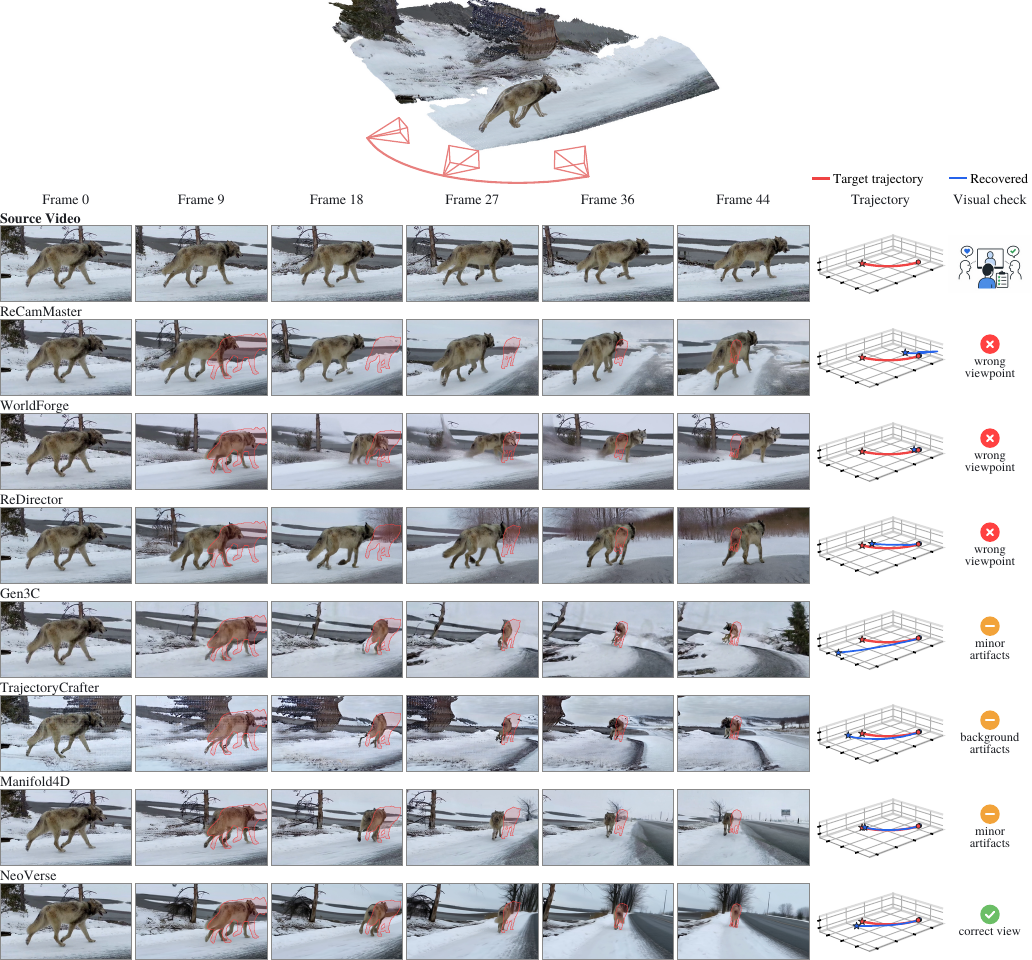}

  \vspace{4pt}

  \scriptsize
  \setlength{\tabcolsep}{2.2pt}
  \renewcommand{\arraystretch}{0.92}
  \resizebox{\linewidth}{!}{%
\begin{tabular}{l ccc ccccccc | cc cccc}
\toprule
 & \multicolumn{10}{c}{Traditional metrics} & \multicolumn{6}{c}{RetakeBench metrics} \\
\cmidrule(lr){2-11} \cmidrule(lr){12-17}
 & \multicolumn{3}{c}{CLIP $\uparrow$} & \multicolumn{7}{c}{VBench $\uparrow$} & \multicolumn{2}{c}{Camera acc. $\downarrow$} & \multicolumn{4}{c}{Object fidelity $\uparrow$} \\
\cmidrule(lr){2-4} \cmidrule(lr){5-11} \cmidrule(lr){12-13} \cmidrule(lr){14-17}
Method & T & F & V & SC & BG & TF & MS & AQ & IQ & OC & RotErr & TransErr & $D$ & $R$ & $\mathrm{cIoU}$ & $R{\cdot}\mathrm{cIoU}$ \\
\midrule
ReCamMaster & 0.314 & 0.960 & \underline{0.933} & \textbf{0.916} & 0.946 & 0.947 & 0.972 & 0.569 & 0.701 & 0.309 & 22.70 & 0.633 & \textbf{1.000} & \textbf{1.000} & 0.102 & 0.102  \\
WorldForge & 0.310 & \underline{0.970} & 0.887 & 0.862 & 0.945 & \textbf{0.969} & \textbf{0.984} & 0.570 & 0.674 & 0.311 & 27.60 & 0.603 & \textbf{1.000} & \textbf{1.000} & 0.308 & \underline{0.308}  \\
ReDirector & \textbf{0.326} & \textbf{0.979} & \textbf{0.941} & \underline{0.909} & \textbf{0.956} & \underline{0.950} & 0.977 & 0.556 & 0.643 & \textbf{0.316} & 7.88 & 0.160 & \textbf{1.000} & \textbf{1.000} & 0.155 & 0.155  \\
Gen3C & 0.288 & 0.951 & 0.864 & 0.708 & 0.919 & 0.948 & \underline{0.982} & 0.546 & 0.660 & 0.293 & \underline{1.90} & 0.307 & \textbf{1.000} & 0.622 & \underline{0.490} & 0.305  \\
TrajectoryCrafter & 0.284 & 0.948 & 0.802 & 0.733 & 0.903 & 0.933 & 0.964 & 0.440 & \textbf{0.741} & 0.265 & \textbf{1.71} & \underline{0.080} & \textbf{1.000} & 0.200 & \textbf{0.534} & 0.107  \\
Manifold4D & \underline{0.320} & 0.966 & 0.895 & 0.806 & \underline{0.947} & 0.936 & 0.975 & \textbf{0.595} & \underline{0.716} & \textbf{0.316} & 2.02 & \textbf{0.047} & \textbf{1.000} & 0.978 & 0.244 & 0.239  \\
NeoVerse & 0.277 & 0.968 & 0.819 & 0.789 & 0.900 & 0.934 & 0.979 & \underline{0.583} & 0.695 & 0.307 & 2.02 & 0.147 & \textbf{1.000} & \textbf{1.000} & 0.429 & \textbf{0.429}  \\
\bottomrule
\end{tabular}%
  }
  \caption{\textbf{Wolf case} (yaw $-80^\circ$, radius scale $0.9$). ReDirector has the best score in five CLIP/VBench columns and ReCamMaster and WorldForge in three more, yet all three end at the wrong viewpoint ($\mathrm{RotErr}=7.9^\circ$, $22.7^\circ$, $27.6^\circ$; $\mathrm{cIoU}\le0.31$). TrajectoryCrafter follows the trajectory most closely ($\mathrm{RotErr}=1.71^\circ$), but the wolf fails recognition in most frames ($R=0.200$). NeoVerse, the only generated video judged correct, has the best $R{\cdot}\mathrm{cIoU}$ ($0.429$) and ranks first on RetakeBench.}
  \label{fig:app_wolf}
\end{figure*}

\begin{figure*}[tp]
  \centering
  \includegraphics[width=\linewidth]{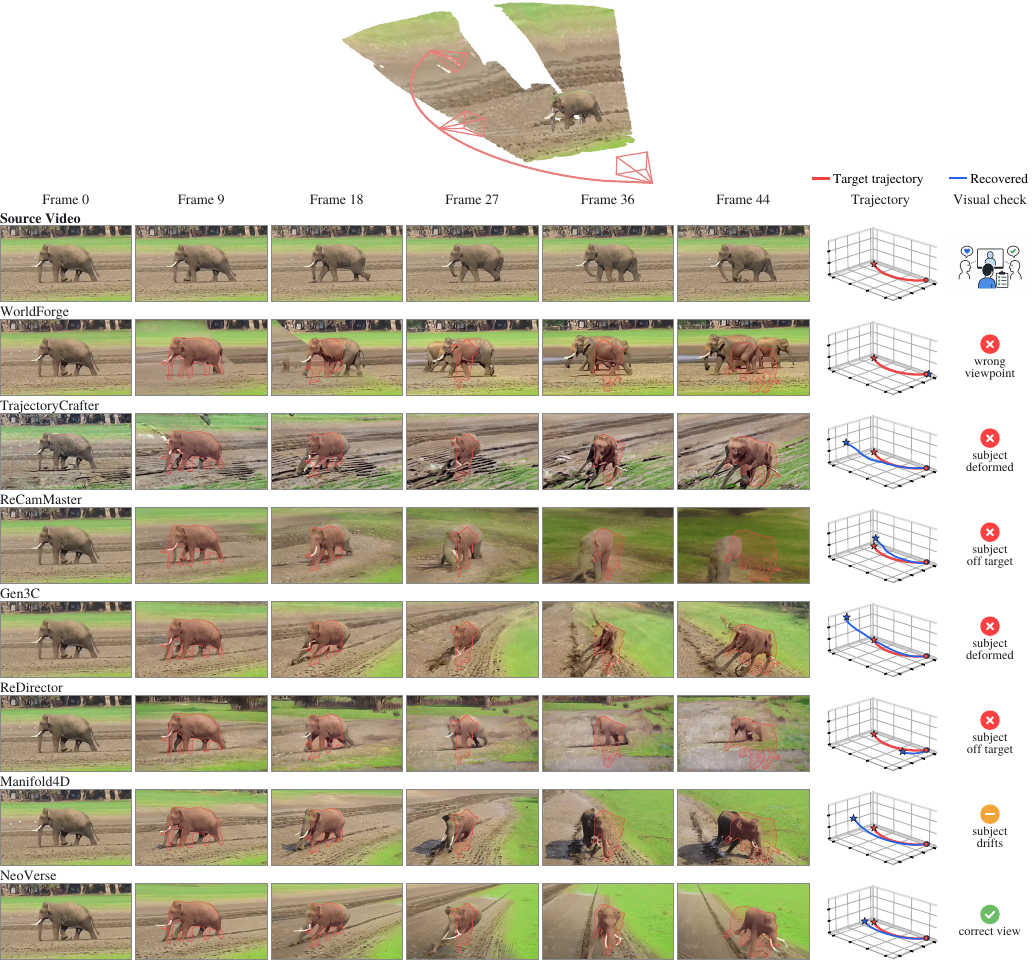}

  \vspace{4pt}

  \scriptsize
  \setlength{\tabcolsep}{2.2pt}
  \renewcommand{\arraystretch}{0.92}
  \resizebox{\linewidth}{!}{%
\begin{tabular}{l ccc ccccccc | cc cccc}
\toprule
 & \multicolumn{10}{c}{Traditional metrics} & \multicolumn{6}{c}{RetakeBench metrics} \\
\cmidrule(lr){2-11} \cmidrule(lr){12-17}
 & \multicolumn{3}{c}{CLIP $\uparrow$} & \multicolumn{7}{c}{VBench $\uparrow$} & \multicolumn{2}{c}{Camera acc. $\downarrow$} & \multicolumn{4}{c}{Object fidelity $\uparrow$} \\
\cmidrule(lr){2-4} \cmidrule(lr){5-11} \cmidrule(lr){12-13} \cmidrule(lr){14-17}
Method & T & F & V & SC & BG & TF & MS & AQ & IQ & OC & RotErr & TransErr & $D$ & $R$ & $\mathrm{cIoU}$ & $R{\cdot}\mathrm{cIoU}$ \\
\midrule
WorldForge & 0.288 & 0.974 & \underline{0.922} & \textbf{0.934} & \textbf{0.960} & \underline{0.958} & \textbf{0.985} & \textbf{0.512} & \underline{0.648} & 0.237 & 66.32 & 0.804 & \textbf{1.000} & \underline{0.978} & 0.452 & 0.442  \\
TrajectoryCrafter & 0.298 & 0.966 & 0.874 & 0.826 & 0.918 & 0.916 & 0.968 & 0.430 & 0.641 & \textbf{0.246} & 14.86 & 0.235 & \textbf{1.000} & 0.244 & \textbf{0.711} & 0.174  \\
ReCamMaster & \textbf{0.313} & 0.973 & 0.912 & 0.868 & 0.884 & \textbf{0.965} & \underline{0.983} & 0.480 & 0.529 & 0.235 & 12.96 & 0.373 & \textbf{1.000} & \underline{0.978} & 0.481 & 0.471  \\
Gen3C & 0.277 & 0.958 & 0.877 & 0.819 & 0.924 & 0.951 & 0.980 & 0.466 & 0.569 & 0.232 & 8.58 & 0.335 & \textbf{1.000} & 0.422 & \underline{0.669} & 0.282  \\
ReDirector & \underline{0.304} & \textbf{0.981} & \textbf{0.926} & \underline{0.893} & 0.937 & 0.957 & 0.977 & 0.469 & \textbf{0.649} & 0.231 & 22.46 & 0.468 & \textbf{1.000} & 0.933 & 0.555 & \textbf{0.518}  \\
Manifold4D & 0.302 & \underline{0.976} & 0.919 & 0.892 & \underline{0.945} & 0.945 & 0.979 & \underline{0.492} & 0.627 & \underline{0.242} & \underline{5.81} & \underline{0.122} & \textbf{1.000} & \textbf{1.000} & 0.505 & \underline{0.505}  \\
NeoVerse & 0.282 & 0.965 & 0.837 & 0.830 & 0.893 & 0.934 & 0.966 & 0.477 & 0.601 & 0.233 & \textbf{1.77} & \textbf{0.075} & \textbf{1.000} & 0.822 & 0.581 & 0.478  \\
\bottomrule
\end{tabular}%
  }
  \caption{\textbf{Elephant case} (yaw $-120^\circ$, pitch $-20^\circ$). The traditional mean rank prefers WorldForge, which has the best score in four VBench columns but ends far from the target viewpoint ($\mathrm{RotErr}=66.3^\circ$). TrajectoryCrafter and Gen3C deform the elephant ($R=0.244$ and $0.422$). ReDirector has the highest $R{\cdot}\mathrm{cIoU}$ ($0.518$) but misses the trajectory ($\mathrm{RotErr}=22.5^\circ$), so it ranks low once camera accuracy is included. NeoVerse, the only generated video judged correct, has the lowest camera errors ($1.77^\circ$, $0.075$) and ranks first.}
  \label{fig:app_elephant}
\end{figure*}

\begin{figure*}[tp]
  \centering
  \includegraphics[width=\linewidth]{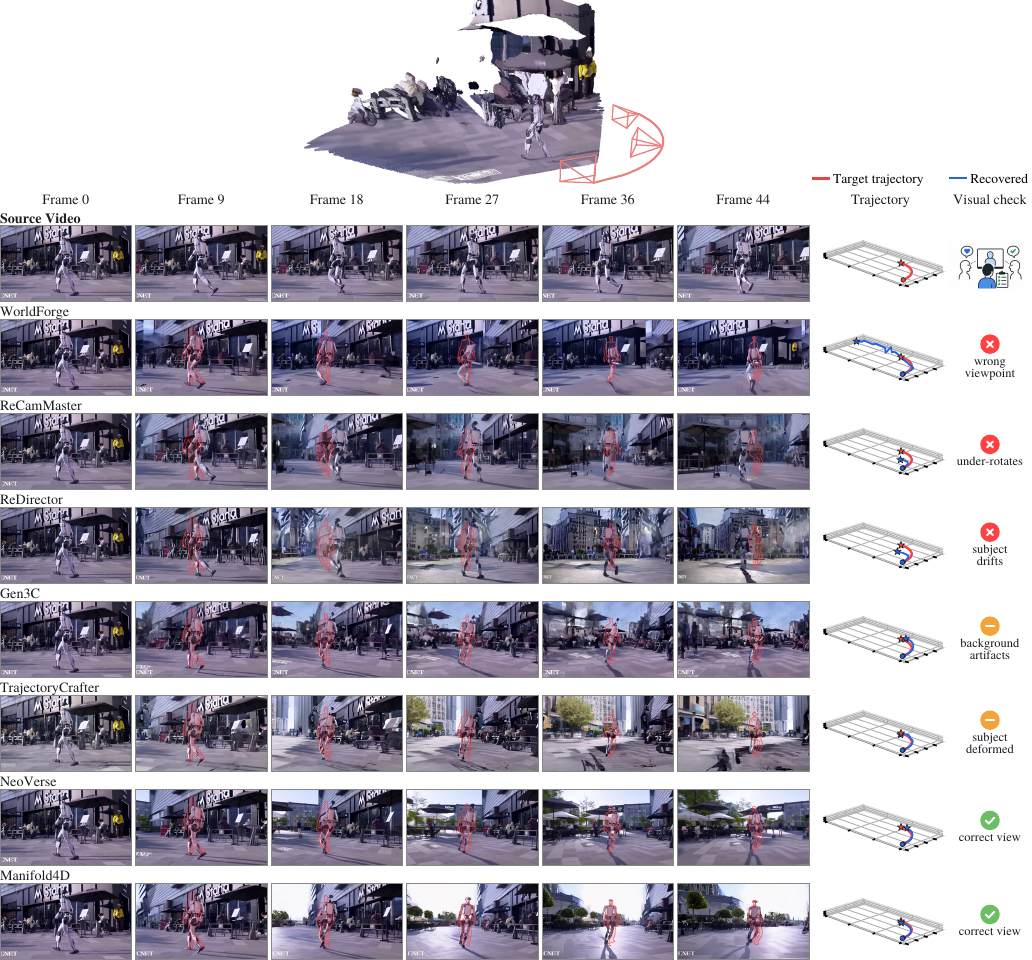}

  \vspace{4pt}

  \scriptsize
  \setlength{\tabcolsep}{2.2pt}
  \renewcommand{\arraystretch}{0.92}
  \resizebox{\linewidth}{!}{%
\begin{tabular}{l ccc ccccccc | cc cccc}
\toprule
 & \multicolumn{10}{c}{Traditional metrics} & \multicolumn{6}{c}{RetakeBench metrics} \\
\cmidrule(lr){2-11} \cmidrule(lr){12-17}
 & \multicolumn{3}{c}{CLIP $\uparrow$} & \multicolumn{7}{c}{VBench $\uparrow$} & \multicolumn{2}{c}{Camera acc. $\downarrow$} & \multicolumn{4}{c}{Object fidelity $\uparrow$} \\
\cmidrule(lr){2-4} \cmidrule(lr){5-11} \cmidrule(lr){12-13} \cmidrule(lr){14-17}
Method & T & F & V & SC & BG & TF & MS & AQ & IQ & OC & RotErr & TransErr & $D$ & $R$ & $\mathrm{cIoU}$ & $R{\cdot}\mathrm{cIoU}$ \\
\midrule
WorldForge & 0.326 & 0.944 & 0.830 & \textbf{0.911} & \underline{0.898} & \textbf{0.936} & \textbf{0.981} & 0.520 & 0.469 & \textbf{0.343} & 2.38 & 0.529 & \textbf{1.000} & 0.378 & \textbf{0.535} & 0.202  \\
ReCamMaster & \underline{0.374} & \textbf{0.965} & \textbf{0.896} & \underline{0.898} & 0.877 & \underline{0.925} & 0.974 & \underline{0.635} & 0.530 & \underline{0.338} & 12.61 & 0.229 & \textbf{1.000} & \textbf{1.000} & 0.258 & 0.258  \\
ReDirector & 0.362 & 0.947 & 0.841 & 0.846 & 0.884 & 0.893 & 0.962 & 0.625 & 0.546 & 0.337 & 4.33 & 0.230 & \textbf{1.000} & \textbf{1.000} & 0.275 & 0.275  \\
Gen3C & 0.366 & 0.932 & 0.830 & 0.859 & 0.878 & 0.910 & 0.973 & 0.536 & 0.484 & 0.328 & 2.91 & 0.056 & \textbf{1.000} & 0.467 & 0.449 & 0.209  \\
TrajectoryCrafter & 0.366 & 0.948 & 0.820 & 0.813 & 0.893 & 0.893 & 0.959 & 0.554 & 0.574 & 0.322 & \textbf{0.48} & \textbf{0.034} & \textbf{1.000} & 0.467 & 0.413 & 0.193  \\
NeoVerse & 0.369 & \underline{0.952} & \underline{0.869} & 0.871 & 0.866 & 0.909 & \underline{0.979} & \textbf{0.636} & \textbf{0.624} & 0.336 & \underline{0.67} & 0.052 & \textbf{1.000} & \textbf{1.000} & 0.440 & \underline{0.440}  \\
Manifold4D & \textbf{0.379} & 0.950 & \underline{0.869} & 0.862 & \textbf{0.913} & 0.904 & 0.970 & 0.622 & \underline{0.596} & 0.336 & 1.99 & \underline{0.035} & \textbf{1.000} & \textbf{1.000} & \underline{0.513} & \textbf{0.513}  \\
\bottomrule
\end{tabular}%
  }
  \caption{\textbf{Robot case 1} (yaw $90^\circ$, radius scale $1.1$). WorldForge has the best score in four VBench columns and ReCamMaster in two CLIP columns. ReCamMaster under-rotates ($\mathrm{RotErr}=12.6^\circ$). WorldForge rotates correctly but translates wrongly ($\mathrm{TransErr}=0.529$) and breaks the robot ($R=0.378$). TrajectoryCrafter has the lowest camera errors but deforms the robot ($R=0.467$). Manifold4D and NeoVerse are judged correct, stay within $2^\circ$ of the trajectory with $R=1.000$, and lead $R{\cdot}\mathrm{cIoU}$ ($0.513$ and $0.440$).}
  \label{fig:app_robot_jylMk}
\end{figure*}

\begin{figure*}[tp]
  \centering
  \includegraphics[width=\linewidth]{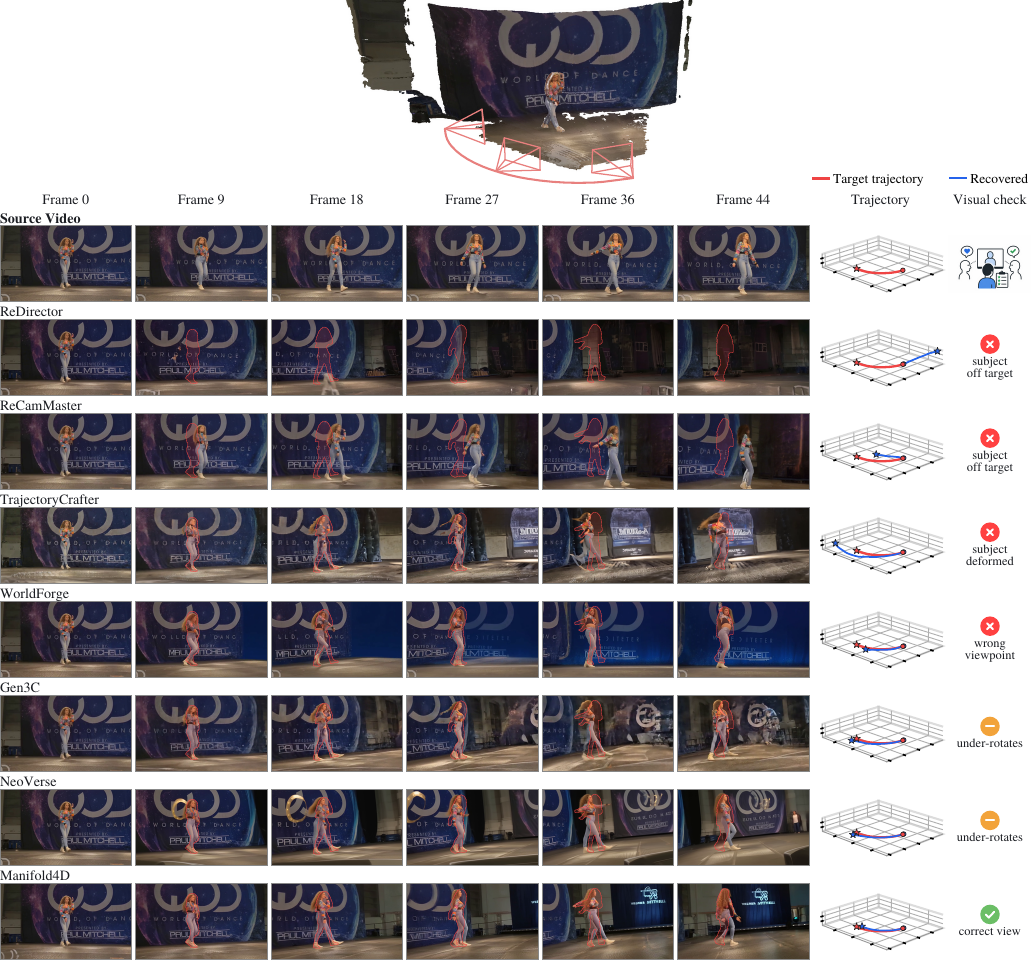}

  \vspace{4pt}

  \scriptsize
  \setlength{\tabcolsep}{2.2pt}
  \renewcommand{\arraystretch}{0.92}
  \resizebox{\linewidth}{!}{%
\begin{tabular}{l ccc ccccccc | cc cccc}
\toprule
 & \multicolumn{10}{c}{Traditional metrics} & \multicolumn{6}{c}{RetakeBench metrics} \\
\cmidrule(lr){2-11} \cmidrule(lr){12-17}
 & \multicolumn{3}{c}{CLIP $\uparrow$} & \multicolumn{7}{c}{VBench $\uparrow$} & \multicolumn{2}{c}{Camera acc. $\downarrow$} & \multicolumn{4}{c}{Object fidelity $\uparrow$} \\
\cmidrule(lr){2-4} \cmidrule(lr){5-11} \cmidrule(lr){12-13} \cmidrule(lr){14-17}
Method & T & F & V & SC & BG & TF & MS & AQ & IQ & OC & RotErr & TransErr & $D$ & $R$ & $\mathrm{cIoU}$ & $R{\cdot}\mathrm{cIoU}$ \\
\midrule
ReDirector & 0.264 & 0.945 & 0.627 & 0.816 & 0.796 & 0.956 & 0.985 & 0.336 & 0.506 & 0.159 & 32.21 & 1.230 & 0.333 & 0.267 & 0.103 & 0.028  \\
ReCamMaster & \underline{0.369} & \textbf{0.953} & \textbf{0.841} & \textbf{0.928} & 0.863 & \underline{0.960} & 0.986 & \underline{0.474} & 0.643 & 0.310 & 21.26 & 0.417 & \textbf{1.000} & \textbf{1.000} & 0.118 & 0.118  \\
TrajectoryCrafter & 0.349 & 0.915 & 0.709 & 0.845 & 0.842 & 0.937 & 0.975 & 0.449 & 0.651 & 0.245 & 8.18 & 0.118 & \textbf{1.000} & 0.667 & 0.470 & 0.313  \\
WorldForge & \textbf{0.373} & 0.946 & 0.782 & 0.895 & 0.862 & \textbf{0.964} & \textbf{0.987} & 0.402 & \textbf{0.719} & 0.296 & 3.34 & 0.106 & \textbf{1.000} & \textbf{1.000} & \underline{0.568} & \underline{0.568}  \\
Gen3C & 0.350 & 0.936 & 0.770 & 0.870 & 0.857 & 0.940 & 0.982 & 0.454 & 0.561 & \textbf{0.325} & \underline{1.09} & \underline{0.068} & \textbf{1.000} & \textbf{1.000} & 0.524 & 0.524  \\
NeoVerse & 0.354 & 0.947 & 0.795 & \underline{0.897} & \underline{0.887} & 0.937 & \textbf{0.987} & \textbf{0.477} & \underline{0.670} & 0.298 & 1.44 & \textbf{0.036} & \textbf{1.000} & \textbf{1.000} & 0.547 & 0.547  \\
Manifold4D & 0.367 & \underline{0.949} & \underline{0.812} & 0.882 & \textbf{0.893} & 0.947 & 0.981 & 0.421 & 0.658 & \underline{0.314} & \textbf{1.01} & 0.084 & \textbf{1.000} & \textbf{1.000} & \textbf{0.622} & \textbf{0.622}  \\
\bottomrule
\end{tabular}%
  }
  \caption{\textbf{Dancer case 2} (yaw $-100^\circ$, radius scale $0.7$). The traditional mean rank prefers ReCamMaster (best CLIP-F, CLIP-V, and SC), which misses the trajectory ($\mathrm{RotErr}=21.3^\circ$) and leaves the dancer off target ($\mathrm{cIoU}=0.118$); ReDirector loses the dancer in two thirds of the frames ($D=0.333$). Manifold4D, the only video judged correct, has the lowest $\mathrm{RotErr}$ ($1.01^\circ$) and the highest $R{\cdot}\mathrm{cIoU}$ ($0.622$).}
  \label{fig:app_dancer5Cvw}
\end{figure*}

\begin{figure*}[tp]
  \centering
  \includegraphics[width=\linewidth]{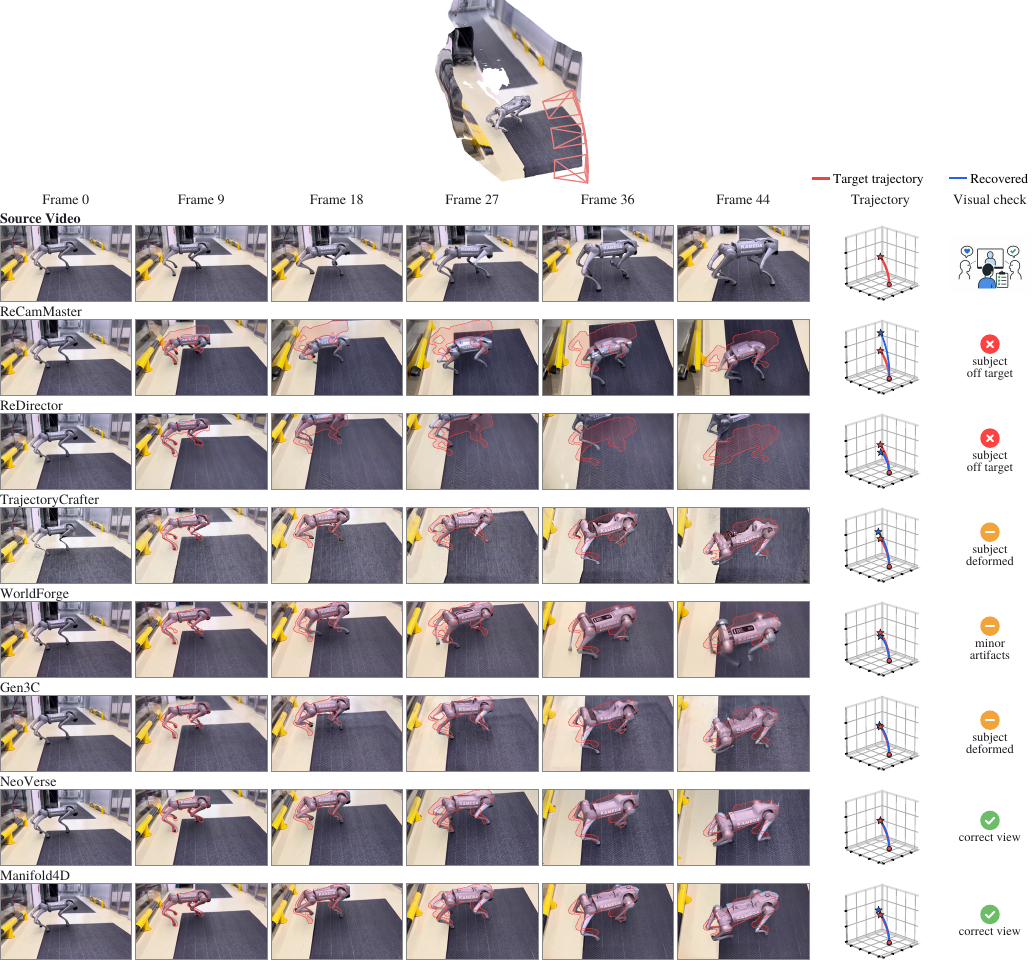}

  \vspace{4pt}

  \scriptsize
  \setlength{\tabcolsep}{2.2pt}
  \renewcommand{\arraystretch}{0.92}
  \resizebox{\linewidth}{!}{%
\begin{tabular}{l ccc ccccccc | cc cccc}
\toprule
 & \multicolumn{10}{c}{Traditional metrics} & \multicolumn{6}{c}{RetakeBench metrics} \\
\cmidrule(lr){2-11} \cmidrule(lr){12-17}
 & \multicolumn{3}{c}{CLIP $\uparrow$} & \multicolumn{7}{c}{VBench $\uparrow$} & \multicolumn{2}{c}{Camera acc. $\downarrow$} & \multicolumn{4}{c}{Object fidelity $\uparrow$} \\
\cmidrule(lr){2-4} \cmidrule(lr){5-11} \cmidrule(lr){12-13} \cmidrule(lr){14-17}
Method & T & F & V & SC & BG & TF & MS & AQ & IQ & OC & RotErr & TransErr & $D$ & $R$ & $\mathrm{cIoU}$ & $R{\cdot}\mathrm{cIoU}$ \\
\midrule
ReCamMaster & 0.282 & \underline{0.949} & 0.802 & 0.862 & \underline{0.894} & \textbf{0.960} & \underline{0.984} & \textbf{0.434} & \underline{0.714} & 0.252 & 3.44 & 0.253 & \textbf{1.000} & \textbf{1.000} & 0.246 & 0.246  \\
ReDirector & 0.264 & \textbf{0.951} & 0.738 & 0.868 & 0.858 & 0.950 & 0.979 & 0.400 & 0.705 & 0.211 & 2.25 & 0.179 & \textbf{1.000} & 0.933 & 0.342 & 0.319  \\
TrajectoryCrafter & \underline{0.304} & 0.926 & 0.788 & 0.829 & 0.852 & \underline{0.953} & 0.979 & 0.401 & 0.701 & 0.262 & 0.95 & 0.056 & \textbf{1.000} & 0.267 & 0.635 & 0.169  \\
WorldForge & 0.295 & 0.928 & 0.807 & 0.858 & \textbf{0.915} & 0.949 & 0.980 & \underline{0.433} & 0.686 & \underline{0.273} & 3.02 & 0.094 & \textbf{1.000} & \textbf{1.000} & 0.591 & 0.591  \\
Gen3C & 0.295 & 0.923 & 0.805 & 0.845 & \underline{0.894} & 0.952 & \textbf{0.986} & 0.416 & 0.663 & \textbf{0.283} & 1.07 & \underline{0.040} & \textbf{1.000} & 0.356 & \textbf{0.696} & 0.247  \\
NeoVerse & \textbf{0.308} & 0.948 & \underline{0.819} & \textbf{0.871} & 0.839 & 0.945 & 0.983 & 0.410 & 0.712 & 0.246 & \underline{0.93} & \underline{0.040} & \textbf{1.000} & \textbf{1.000} & 0.651 & \underline{0.651}  \\
Manifold4D & 0.293 & 0.937 & \textbf{0.824} & \textbf{0.871} & 0.863 & 0.946 & 0.980 & 0.430 & \textbf{0.721} & 0.255 & \textbf{0.39} & \textbf{0.008} & \textbf{1.000} & 0.978 & \underline{0.683} & \textbf{0.668}  \\
\bottomrule
\end{tabular}%
  }
  \caption{\textbf{Robot case 2} (pitch $-50^\circ$: the camera rises above the robot, radius scale $0.6$). ReCamMaster, preferred by the traditional mean rank, keeps the robot plausible but off target ($\mathrm{cIoU}=0.246$). TrajectoryCrafter and Gen3C follow the trajectory ($\mathrm{RotErr}\le1.1^\circ$) but deform the robot ($R=0.267$ and $0.356$). Manifold4D and NeoVerse, both judged correct, lead $R{\cdot}\mathrm{cIoU}$ ($0.668$ and $0.651$).}
  \label{fig:app_robot_QZs6}
\end{figure*}

\Cref{fig:app_dancer46,fig:app_wolf,fig:app_elephant,fig:app_robot_jylMk,fig:app_dancer5Cvw,fig:app_robot_QZs6} show the remaining paper cases in the layout of \cref{fig:case_main} of the main paper: the point cloud, then the source video and the seven methods at frames 0/9/18/27/36/44 (pseudo ground-truth target mask in faint red from frame 9 on) with the recovered camera trajectory and the visual-check rating. \textbf{Bold} and \underline{underline} mark the best and second-best method per column (no second best for ties). These videos use compressed source clips (\cref{app:visual_check}).

\end{document}